\documentclass[10pt,twocolumn,letterpaper]{article}
\ifdefined\pdfminorversion
\fi

\ifdefined\pdfgentounicode
  \input{glyphtounicode}
\fi
\usepackage{cmap}  

\usepackage[T1]{fontenc}
\usepackage[pagenumbers]{cvpr}
\usepackage{comment}

\usepackage{bm}
\usepackage{tikz}
\usepackage{array}
\usepackage{tabularx}
\usepackage{booktabs}
\usepackage{amssymb}
\usepackage{threeparttable}

\usepackage{lscape}
\usepackage{multirow}
\usepackage{makecell}
\usepackage{pifont}

\newcommand{\vx}{\boldsymbol{x}}

\newcommand{\x}{\boldsymbol{x}}

\newcommand{\X}{\boldsymbol{X}}

\newcommand{\citeS}[1]{\cite{#1}}

\definecolor{cvprblue}{rgb}{0.21,0.49,0.74}
\usepackage[pagebackref,breaklinks,colorlinks,allcolors=cvprblue]{hyperref}

\title{Focal Shift: Depth from Differential Parallax and Defocus}
\author{
Hitoshi Nagata$^{1*}$\quad Junjie Luo$^{1*}$ \quad Wei Xu$^{1}$ \quad Dylan Chu$^{1}$ \quad Emma Alexander$^{2}$ \quad Qi Guo$^{1}$\\[0.5em]
{\normalsize $^{1}$Purdue University, West Lafayette, IN, USA\quad $^{2}$Northwestern University, Evanston, IL, USA}\\[0.3em]
{\small $^{*}$Equal contribution}
}

\begin{document}

\maketitle
\begin{abstract}
We introduce Focal Shift, a camera with concurrent lateral and axial lens translations for efficient depth and optical flow estimation. It solves depth and, assuming subpixel scene motion, optical flow, in closed form from the combination of differential parallax and defocus. We show that this leads to higher depth accuracy than using either of the differential cues alone. On synthetic benchmarks with uniform optical specifications, Focal Shift achieves the longest working range among the previous, rule-based methods for both depth-only and joint depth--flow estimation at low computational cost. We present a prototype camera with a 12~mm total track length and a 0.6~mm baseline demonstrating joint depth and flow estimation over 0.4--1.2~m.

\end{abstract}

\section{Introduction}

Depth from differential defocus (DfDD) uses analytical solutions based primarily on local filtering and arithmetic to generate per-pixel depth and confidence from a set of differently defocused images~\cite{alexander2016focal,guo2017focal,guo2019compact,luo2025focal}. Its low computational complexity makes it attractive for artificial platforms with limited onboard power and computing resources~\cite{Ferreira2026SpiderCam}. However, the depth cue it relies on, the image intensity variation arising from differential changes in the camera optics, is inherently weak and susceptible to noise, limiting depth estimation accuracy. Increasing the signal level is central to improving the accuracy of this family of methods.

\begin{figure}
    \centering
    \includegraphics[width=\linewidth]{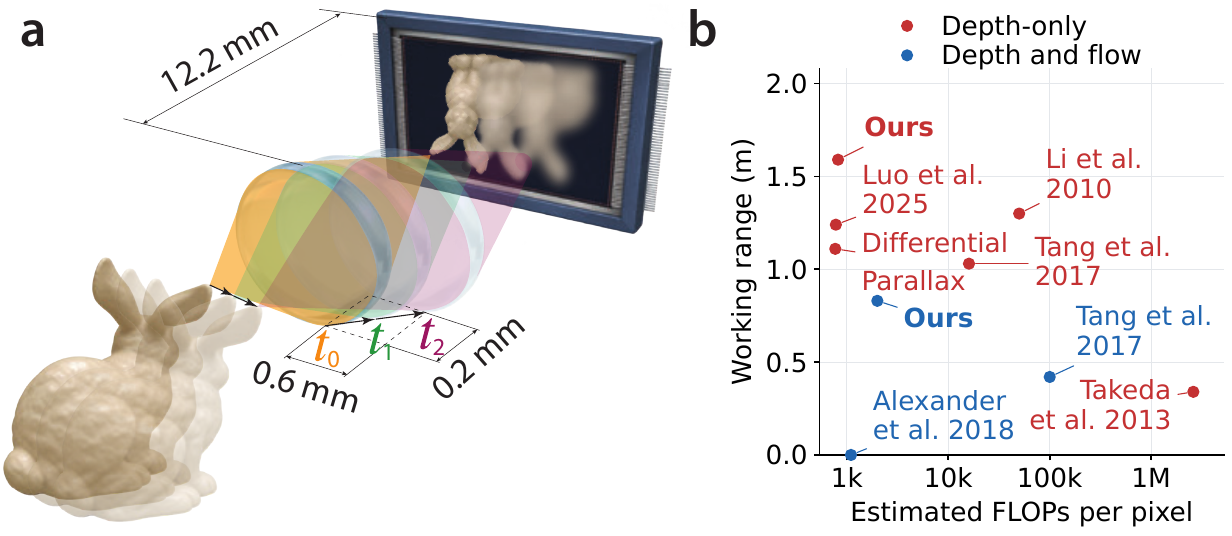}
    \caption{(a) Focal Shift principle. The camera captures a series of images of the scene while varying its lens position along a linear trajectory with both lateral and axial components. The per-pixel depth and flow maps can be estimated in closed form from these images. The specifications shown are those of our prototype: a nominal lens--sensor distance of 12.2 mm and lens translation spans of 0.6 mm laterally and 0.2 mm axially. (b) Working range versus computational cost on the LS dataset. Red circles denote depth-only estimation on static scenes; blue circles denote joint depth and flow estimation on dynamic scenes. Working range is the length of the longest contiguous depth interval with mean relative depth error below 10\%; joint estimation additionally requires flow EPE below 0.5 px per frame. Focal Shift achieves the longest working range among the compared methods in both settings. Focal Flow has no qualifying joint interval and is plotted at zero. Dataset details are provided in Sec.~\ref{sec:simulation}.}
    \label{fig:teaser}
\end{figure}

We present \textit{Focal Shift}, a DfDD camera with two types of concurrent optical variation: lateral and axial translations of the lens (Fig.~\ref{fig:teaser}a). The lateral and axial shifts produce depth-dependent parallax and changes in defocus, respectively. We derive the Focal Shift constraint: in a stationary environment, the combined change in image intensity from these two variations is analytically related to scene depth. The signal level from these two variations is higher overall than that from either variation alone, leading to higher depth accuracy than varying only the lateral or axial lens position. Furthermore, assuming sub-pixel scene motion between captures, per-pixel flow can also be incorporated into the Focal Shift constraint, yielding a joint solution for scene depth and motion.

We develop a robust implementation of the Focal Shift constraint to solve for per-pixel depth and motion. First, we introduce an $N$-capture solution scheme that allows us to solve the relationship using an arbitrary number of images recorded along the lens motion trajectory. This includes solving for the motion-induced displacements between adjacent frames and the scene depth at a reference frame. Furthermore, we propose a confidence metric based on agreement with the Focal Shift constraint within a local patch. Our simulation analysis shows that the proposed confidence metric is more effective at predicting the reliability of depth predictions than the confidence metrics used in previous work~\cite{luo2025focal,luo2025depth}.

We evaluate Focal Shift against previous physics-based depth-from-defocus (DfD) methods, stereo methods operating at a micro-baseline, methods that fuse defocus and stereo, and joint DfD and flow solutions~\cite{luo2025focal,alexander2018focal,tang2017depth,li2010dual,takeda2013fusing} on synthetic benchmark datasets. Fig.~\ref{fig:teaser}b shows that, under uniform optical specifications, the proposed method achieves the longest working range, a key characterization of accuracy, for both depth-only estimation on stationary scenes and joint depth and flow estimation on dynamic scenes, at nearly the lowest computational cost. We define working range as the depth span over which the relative depth error is below $10\%$ and the flow error is below $0.5$\,px.
Finally, we demonstrate a camera prototype with a total track length of only 12~mm and a baseline of 0.6~mm. It achieves a working range from 0.4~m to 1.2~m for joint estimation of depth and flow using three captures.

The main contributions of this paper are:
\begin{enumerate}
    \item A closed-form depth and flow formulation that jointly uses differential parallax and differential defocus.
    \item A robust implementation of the formulation that incorporates an arbitrary number of captures and an effective confidence metric.
    \item A thorough evaluation of the proposed system through both simulation and a camera prototype.
\end{enumerate}

\section{Related Work}

Depth from differential defocus (DfDD) estimates depth from differential variations in parallax or defocus through analytical relationships between image derivatives and scene geometry~\cite{alexander2019theory}. These relationships admit closed-form solutions, avoiding the exhaustive disparity or depth search used by conventional matching-based methods~\cite{scharstein2002taxonomy, hirschmuller2008stereo_SGBM, chang2018pyramid}, supporting low-power implementations such as SpiderCam~\cite{Ferreira2026SpiderCam}. 

Differential parallax and differential defocus provide complementary depth cues: defocus can remain informative for texture variations perpendicular to the baseline, where parallax provides no signal~\cite{takeda2013fusing}, while parallax can retain depth sensitivity where defocus change vanishes~\cite{guo2017focal}. See \cite{schechner2000depth} for a deep theoretical comparison of the defocus and stereo triangulation cues. Although the general DfDD theory admits an analytical depth solution that combines both cues, existing DfDD methods typically exploit only one. Prior work has induced differential parallax through small changes in perspective~\cite{farid1998range} and differential defocus through changes in optical power~\cite{guo2017focal,guo2019compact, luo2026compact}, sensor distance~\cite{luo2025focal,Ferreira2026SpiderCam}, relative position~\cite{alexander2016focal,alexander2018focal}, or combinations of optical variations~\cite{luo2025depth}. Existing works on jointly utilizing parallax and defocus for depth estimation~\cite{li2010dual,takeda2012coded,tan2021codedstereo, lopez2024low, liu2025learned,ou2025learning, luo2026d3s} require candidate search, iterative optimizations, or sophisticated data-driven models. To our knowledge, no existing depth sensing prototype jointly exploits differential parallax and differential defocus for depth estimation through a low-complexity, analytical solution.

Differential parallax and differential defocus 
can be obtained through changes in relative scene--camera motion or camera parameters. Several prototypes use specialized optics to capture differently defocused images simultaneously, avoiding inter-capture scene displacement~\cite{guo2019compact,luo2025focal,Ferreira2026SpiderCam, luo2026compact}. Complementary to the snapshot acquisition, earlier methods jointly estimate defocus blur and image motion using iterative optimization~\cite{myles1998recovering,deschenes2004unified} or candidate search~\cite{tang2017depth}. Focal Flow analytically estimates depth and scene velocity from differential image motion and defocus~\cite{alexander2016focal,alexander2018focal}. However, its internally fixed camera derives defocus changes solely from relative scene--camera motion. Small changes in scene distance, particularly at larger depths, produce weak differential-defocus signals.

\section{Depth Estimation Theory}
\label{sec:theory}

\begin{figure}[t]
    \centering
    \includegraphics[width=0.9\linewidth]{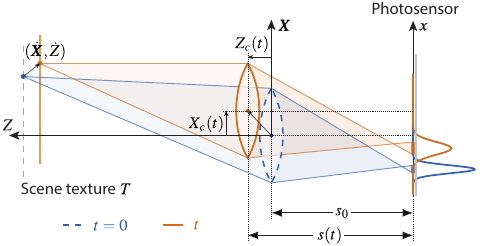}
    \caption{Differential parallax and defocus with scene motion. The lens center $(\X_c, Z_c)$ translates relative to a fixed photosensor while the front-parallel scene at depth $Z$ may move locally with velocity $(\dot{\X}, \dot{Z})$. Blue dashed and orange solid outlines indicate the lens position at different time frames $t$. The curves on the photosensor illustrate the point spread function of a corresponding scene point at each time frame.}
    \label{fig:theory}
\end{figure}

\paragraph{Image Formation.}
We consider a camera with a movable thin lens and a fixed sensor imaging a
locally front-parallel scene with small, unknown per-pixel motion (Fig.~\ref{fig:theory}). The lens center has world coordinates $(\X_c(t),Z_c(t))$, where $\X_c=(X,Y)^\top$ represents the lateral coordinates, $Z$ denotes the axial coordinate, and $t$ is a pseudo-time argument that parameterizes the lens motion. For simplicity, we define the world origin at the lens center at $t=0$, so $\X_c(0)=\bm{0}$ and $Z_c(0)=0$. The optical power $\rho$ and aperture scale $A$ remain fixed. The photosensor is fixed at $Z=-s_0$, giving the sensor distance $s(t)=s_0+Z_c(t)$. The pixel pitch is denoted as $p$. We define the aligned images $I(\x;t)$ as the raw images recorded by the photosensor with registered principal points and magnification:
\begin{equation}
    I(\x;t)=I_{\mathrm{raw}}\!\left(
    \frac{\X_c(t)}{p}-\frac{s(t)}{s_0}\x;t\right),
    \label{eq:coordinate_compensation}
\end{equation}
where $I_{\mathrm{raw}}$ represents the raw images. 

We assume locally constant depth and velocity and consider regions away from occlusion boundaries. For each pixel $\x$ in the aligned image $I(\x;t)$, we denote the depth and velocity of the scene point whose chief ray maps to $\x$ by $Z(\x)$ and $(\dot{\X}(\x),\dot{Z}(\x))$, respectively. Throughout the paper, $\dot{\Box}$ denotes differentiation with respect to $t$.

Mathematically, the registered image around a pixel $\x$ is the convolution of the point spread function (PSF) $k$ and the magnified scene texture $T$:
\begin{equation}
    I(\x;t)=k(\x;t)*
        T\!\left(\X_c+\frac{(Z-Z_c)p}{s_0}\x;t\right).
    \label{eq:form}
\end{equation}
Starting from here, we suppress the time argument $t$ of optical parameters, e.g., $\X_c$ and $Z_c$, unless necessary. 

Assume the PSF $k(\x;t)$ follows the 2D Gaussian profile:
\begin{equation}
    k(\x;t)=\frac{1}
        {2\pi}\sigma(t)^{-2}\left|\Sigma\right|^{-\frac{1}{2}}\exp\!\left[-\frac{\x^\top\Sigma^{-1}\x}{2\sigma(t)^2}\right],
    \label{eq:gaussian_psf}
\end{equation}
with a fixed, positive-definite, dimensionless pupil covariance $\Sigma\in \mathbb{R}^{2\times 2}$ and a varying signed defocus scale $\sigma$ determined by the optical parameters:
\begin{equation}
    \sigma(t)=\frac{A s_0}{p}\left(\frac{1}{Z-Z_c(t)}+\frac{1}{s(t)}-\rho\right).
    \label{eq:defocus_scale}
\end{equation}
At $\sigma=0$, the PSF is understood as its delta-function limit.

\paragraph{Differential Constraint.}
All differential quantities below are evaluated at $t=0$, where $Z_c=0$ and $s=s_0$. Let $\nabla^2 =\nabla^\top\Sigma\nabla$ denote a Laplacian operator in the $\x$-coordinate system, and let $Z_f=(\rho-1/s_0)^{-1}$ represent the depth of the focal plane at $t=0$.

The derivative of the Gaussian PSF obeys~\cite{alexander2016focal}:
\begin{equation}
    \dot k=\sigma\dot\sigma\,\nabla^2 k.
    \label{eq:dfdd}
\end{equation}
We omit the image coordinate $\x$ unless needed. By plugging Eq.~\ref{eq:dfdd} into the time differentiation of Eq.~\ref{eq:form}, we obtain the general differential constraint that connects scene depth $Z$, velocity $(\dot{\X},\dot{Z})$, and image derivatives: 
\begin{equation}
\begin{aligned}
    \dot I&=\left[\frac{s_0}{pZ}(\dot{\X}_c-\dot{\X})
        +\frac{\dot{Z}-\dot s}{Z}\x\right]^\top I_{\x} \\
        &-\frac{A s_0\sigma}{p}
        \left[\frac{(\dot{Z}-\dot s)}{Z_f Z}+\frac{\dot s}{s_0^2}\right]
        \nabla^2 I.
\end{aligned}
    \label{eq:target_motion_constraint_general}
\end{equation}
In practice, we observe ${\dot{Z}-\dot s}\ll{Z}$, and the dilation and blur contributions caused by changes in the lens-to-scene distance, $Z - Z_c(t)$, are negligible. Thus, Eq.~\ref{eq:target_motion_constraint_general} can be simplified to:
\begin{equation}
\begin{aligned}
    \dot I \simeq{}
    \underbrace{
        \frac{s_0}{pZ}
        (\dot{\X}_c-\dot{\X})^\top
    }_{\boldsymbol{v}_1^\top}
    I_{\x} 
    -
    \underbrace{
        \alpha
        \left(\frac{1}{Z}-\frac{1}{Z_f}\right)
    }_{v_2}
    \nabla^2 I.
\end{aligned}
\label{eq:target_motion_constraint_noZ}
\end{equation}
where $\alpha =\left(A/p\right)^2 \dot s$. This provides a per-pixel linear equation with three unknowns, $\boldsymbol{v}_1$ and $v_2$, which can then be used to solve for the scene depth $Z$ and velocity $\dot{\X}$. 

\paragraph{Relationship to Previous Work.} Compared with the general DfDD constraint~\cite{alexander2019theory}, Eq.~\ref{eq:target_motion_constraint_noZ} eliminates the radial derivative term $\vx I_{\vx}$ through the magnification correction in Eq.~\ref{eq:form}, greatly improving numerical stability in practical implementations. This term is difficult to estimate accurately using finite differences at both the image boundaries and the image center. Eq.~\ref{eq:target_motion_constraint_noZ} specializes to the Focal Flow constraint~\cite{alexander2016focal} when the lens moves only laterally, $\dot{s}=0$, and the target's Z-motion is non-negligible, $\dot{Z} \neq 0$. If we assume the scene is stationary, i.e., $\dot{\X} = \boldsymbol{0}$, Eq.~\ref{eq:target_motion_constraint_noZ} reduces to the viewpoint--sensor-distance specialization of the closed-form D$^3$ solution~\cite{luo2026d3s}. If we further assume the lens moves only axially, i.e., $\dot{\X}_c = \boldsymbol{0}$, Eq.~\ref{eq:target_motion_constraint_noZ} becomes the Focal Split constraint~\citeS{luo2025focal,Ferreira2026SpiderCam}.

\section{Implementation}
\label{sec:acquisition}

\paragraph{Image Acquisition.}
We acquire $N$ images $\{I_i\}$ while translating the lens along a pre-defined, linear trajectory, with lens center set fixed at $(t_i\dot{\X}_c, t_i \dot{Z}_c)$ and corresponding sensor distances $s_0+t_i\dot s$ when capturing image $I_i$. The optical power and aperture remain fixed. Each image $I_i$ is coordinate compensated using Eq.~\ref{eq:coordinate_compensation}. We choose an image $I_r$ as the motion-coordinate reference, and define $\bm d_i(\x)$ as the additional motion-induced displacement of image content at pixel $\x$ of image $I_i$ relative to the reference $I_r$ in addition to the optical parallax. Thus, $\bm d_r(\x) = \bm 0$.

\paragraph{Motion-induced Displacement Estimation.} We first estimate the motion-induced displacement fields $\bm d_i(\x)$ by solving the differential constraint (Eq.~\ref{eq:target_motion_constraint_noZ}) on each image pair $(I_i,I_r)$ using first-order finite difference:
\begin{equation}
\begin{aligned}
    \frac{(I_i-I_r)}{t_{ir}}=&
    \left[\frac{s_0}{pZ}\dot{\X}_c
        -\frac{\bm d_i}{t_{ir}}\right]^{\top}
        \left(\mathcal{D}*I^{(ir)}\right)\\
    &-\alpha\left(\frac{1}{Z}-\frac{1}{Z_f^{(ir)}}\right)
        \left(\mathcal{L}*I^{(ir)}\right),
\end{aligned}
    \label{eq:selfcal_pair_fit}
\end{equation}
where $I^{(ir)}=(I_i+I_r)/2$, $t_{ir} = t_i - t_r$, $1/Z_f^{(ir)}=\frac{1}{2}(1/Z_f^{(i)}+1/Z_f^{(r)})$, and $\mathcal D$ and $\mathcal L$ denote first-order and second-order difference filters. We stack Eq.~\ref{eq:selfcal_pair_fit} over captures and local neighborhoods and solve the standard least-squares problem for the motion-induced displacement $\bm d_i(\x)$ and the initial depth estimation $Z(\x)$. 

If the motion-induced displacement $\bm d_i(\x)$ arises solely from the error of the lens location instead of the scene, which we observed to be the case in prototyping, we can assume $\bm d_i(\x)$ to be a constant for each capture $i$ and regularize the displacement estimation by taking the mean or median over the entire $\bm d_i(\x)$ field for each capture.

\paragraph{Local Depth and Confidence Estimation.} Given the estimated per-pixel displacements $\bm d_i(\x)$ for each capture $i$, we incorporate their first-order Taylor expansions directly into the finite differences over all $N$ captures:
\begin{equation}
\begin{aligned}
    \dot I&=\sum_{i=0}^{N-1}\lambda_i I_i', \qquad
    I_{\x}=\mathcal D*\!\sum_{i=0}^{N-1}w_i I_i', \\
    \nabla^2 I&=\mathcal L*\!\sum_{i=0}^{N-1}w_i I_i', \
    \text{where }I_i' = I_i+\bm d_i^\top(\mathcal D*I_i).
\end{aligned}
    \label{eq:selfcal_displacement_compensation}
\end{equation}
The weights satisfy $\sum_i\lambda_i=0$, $\sum_i\lambda_it_i=1$, $\sum_iw_i=1$, $\sum_iw_it_i=0$. A motion-induced displacement $\bm d_i$ contributes $-\bm d_i^\top\nabla I_i$ to the observed image change. 
Substituting the corrected derivatives into Eq.~\ref{eq:target_motion_constraint_noZ} removes the additional displacement contribution and gives
\begin{equation}
\begin{aligned}
    W\simeq & V\left(\frac{1}{Z}\right), \quad \text{where}\
    V=\frac{s_0}{p}\dot{\X}_c^\top I_{\x}
        -\alpha\nabla^2 I, \\
    \ W&=\dot I-\alpha\mathcal{L}*\sum_{i=0}^{N-1}\frac{w_i}{Z_f^{(i)}} I_i', \  Z_f^{(i)}=\left(\rho-\frac{1}{s_0+t_{ir}\dot s}\right)^{-1}.
\end{aligned}
    \label{eq:selfcal_depth}
\end{equation}
We then calculate $Z$ by solving for Eq.~\ref{eq:selfcal_depth} over a small patch:
\begin{equation}
    \hat{Z}=\left(\frac{\mathcal B*(VW)}{\mathcal B*(V^2)}\right)^{-1},
    \label{eq:d3ls}
\end{equation}
where $\mathcal B$ sums pixels over the patch. We reject patches with insufficient signal or nonpositive inverse depth. To quantify the reliability of the depth prediction in each small patch, we use the uncentered coefficient of determination for this fit through the origin:
\begin{equation}
    R^2(\x)=\frac{[\mathcal B*(VW)]^2}
    {[\mathcal B*(V^2)][\mathcal B*(W^2)]}.
    \label{eq:fit_confidence}
\end{equation}
For nonzero denominator terms, $R^2\in[0,1]$. We remap it as
\begin{equation}
    C(\x)=\frac{R^2(\x)}{R^2(\x)+\zeta[1-R^2(\x)]},
    \qquad \zeta>0,
    \label{eq:confidence}
\end{equation}
and retain predictions above a selected threshold. We select $\zeta=9$, so that $R^2(\x)>0.9$ corresponds to $C(\bm{x})>0.5$.

\paragraph{Depth Map Assembly.}
We set the output depth value $Z_{\mathrm{output}}(\x)$ at pixel $\x$ as the mean of all confident patches' depth predictions in its neighborhood $\mathcal N_{\x}$:
\begin{equation}
    Z_{\mathrm{output}}(\x)=
    \begin{cases}
        \displaystyle
        \frac{\sum_{\bm y\in\mathcal K_{\x}}\hat{Z}(\bm y)}
             {|\mathcal K_{\x}|},
             &\mathcal K_{\x}\ne\varnothing,\\
        \text{undefined},&\text{otherwise}.
    \end{cases}
    \label{eq:depth_map_visualization}
\end{equation}
where $\mathcal K_{\x}=\{ \bm y \in \mathcal N_{\x} \mid C(\bm y) > C_{\mathrm{thre}}\}$.

\section{Simulation Results}
\label{sec:simulation}

\begin{figure*}[!t]
    \centering
    \input{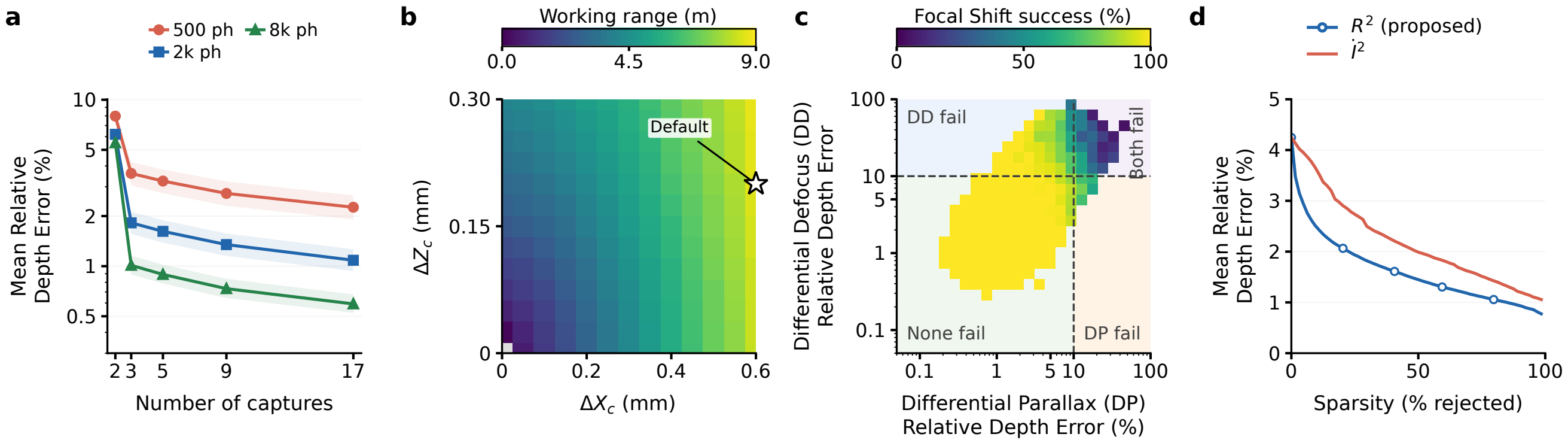}
    \vspace{-0.25in}
    \caption{\textbf{Simulation analysis of Focal Shift estimating depth only.} \textbf{a}, Depth error vs. number of captures. Under a uniform lens travel span, recording three images per prediction balances the accuracy and the number of shots. Shading gives 95\% texture-bootstrap intervals. \textbf{b}, Working range versus lens lateral and axial travel span $\Delta X$ and $\Delta s$, using three captures. Working range is defined as the longest continuous depth interval with mean relative error below 10\% with at least 70\% retained coverage. The star marks the parameter used for the prototype. Increasing $\Delta X$ and $\Delta s$ collectively expands the working range. \textbf{c}, Complementarity of differential cues. Focal Shift can successfully estimate depth at pixels where using only one differential cue would fail. Success is defined as relative depth error below $10\%$; the dashed lines mark this threshold for both individual cues. \textbf{d}, Sparsification curve under different confidence metrics. The proposed confidence metric (Eq.~\ref{eq:confidence}) is more effective in filtering out low-accuracy depth predictions than previously used $\dot{I}^2$. }
    \label{fig:cue_complementarity}
\end{figure*}

In this section, we simulate an optical system that matches the prototype in Sec.~\ref{secsec:prototype}, using the following optical parameters: sensor distance $s_0=12.2$\,mm, Gaussian aperture scale $A=0.25$\,mm, pixel pitch $p=2$\,$\mu$m, and optical power $\rho_0=83.33$\,D. We acquire three images at $t=(-1,0,1)$, with lateral and axial lens steps of 0.3\,mm and 0.1\,mm, respectively, between adjacent acquisitions. The corresponding endpoint spans are $\Delta X_c=0.6$\,mm and $\Delta Z_c=0.2$\,mm. The justifications for selecting these parameters are described in Sec.~\ref{sec:sim_complementarity}.

We use the following computational parameters throughout this section and in the prototype. The temporal and spatial finite-difference weights are $\lambda=(-1,0,1)/2$ and $w=(1,4,1)/6$, respectively. Observations include Poisson noise at 2,000 photons per unit intensity and Gaussian read noise with a standard deviation of 3 photons~\cite{xu2025blurry}. We use Gaussian derivative filters with a scale of 3\,px to denoise the synthesized images and $31\times31$ patches for depth estimation using Eq.~\ref{eq:d3ls}.

We generate two synthetic datasets for evaluation. The Front-Parallel (FP) dataset places 30 MS COCO textures at 13 depths ranging from 0.1 to 2.5\,m, yielding 390 images at a resolution of $400\times400$. The Layered Synthetic (LS) dataset contains 30 scenes at a resolution of $640\times640$, each composed of two to four MS COCO objects~\cite{lin2014microsoft} over a Painting background~\cite{crowley2014search}, with ground-truth depths distributed approximately uniformly over 0.3--2.5\,m. Layers are rendered with depth-dependent PSFs and reprojected for each viewpoint, following~\cite{xu2025blurry,guo2019compact_supp}. Rendering details are provided in the supplementary material.

We study depth-only estimation and joint depth and motion estimation separately, specifying the setting at the beginning of each subsection. For depth-only estimation, the scenes are stationary. To analyze joint depth and displacement estimation, we add independent and random scene motions to each layer of the LS dataset.

\subsection{Analysis}
\label{sec:sim_complementarity}

This sub-section analyzes the parameter selections and the proposed implementations for the depth-only estimations using the FP dataset.

\paragraph{Number of Captures.}
Figure~\ref{fig:cue_complementarity}a analyzes the depth accuracy under different numbers of captures $N$. It varies $N\in\{2,3,5,9,17\}$ uniformly spaced sampling locations over the same 0.6\,mm lateral and 1.344\,D optical-power spans. We use temporal weights $\lambda_i=t_i/\sum_jt_j^2$. 
We test 500, 2,000, and 8,000 photons per unit intensity per capture, with 3-photon read noise. Each setting retains up to the 45 most confident valid patches out of 64 using the confidence metric (Eq.~\ref{eq:confidence}), giving a common density of 70.3\%. At 2,000 photons per capture, mean relative depth error decreases from 1.82\% at $N=3$ to 1.09\% at $N=17$. Exposure and photon budget per capture are fixed within each noise level, so total exposure increases with $N$. According to Fig.~\ref{fig:cue_complementarity}a, $N=3$ balances accuracy and number of captures, which we use for our prototype. 

\paragraph{Lens Travel Span.}
We analyze the effect of different lens travel spans in both lateral and axial directions, $\Delta X_c$ and $\Delta Z_c$. Increasing $\Delta X_c$ and $\Delta Z_c$ corresponds to increasing the signal intensity of differential parallax and differential defocus in $\dot{I}$, respectively. Figure~\ref{fig:cue_complementarity}b displays the working range of each pair of $(\Delta X_c, \Delta Z_c)$ under uniform noise level and output density. Working range is the longest continuous depth interval with mean relative depth error below $10\%$ and retained coverage of at least $70\%$. As shown in the figure, increasing either $\Delta X_c$ or $\Delta Z_c$ will expand the working range. Increasing both $\Delta X_c$ and $\Delta Z_c$ will lead to further working range expansion than only increasing one.

\paragraph{Complementarity of Differential Cues.} Figure~\ref{fig:cue_complementarity}c shows that, by jointly utilizing differential parallax and differential defocus, Focal Shift can successfully predict depth at pixels where using either cue alone would fail. Here, a depth estimate succeeds if its relative error is below $10\%$; estimates with relative error at least $10\%$, or invalid estimates, count as failures. This study proves the complementarity of both differential cues and the empirical advantage of using them jointly.

\paragraph{Confidence.} Figure~\ref{fig:cue_complementarity}d plots the depth error under different confidence thresholds for several confidence metrics. We compare our $R^2$-based confidence (Eq.~\ref{eq:confidence}) with the squared temporal derivative at the patch center, $\dot I^2$, which has been used in prior works~\cite{luo2025focal,luo2025depth}. The proposed confidence shows a significantly smaller area under the curve, demonstrating that it is more effective in filtering out unreliable depth predictions.

\subsection{Depth Estimation on Static Scenes}
\label{sec:sim_compare}

\begingroup
\newcommand{\simpct}[1]{#1\%}
\newsavebox{\simtablebox}
\newcommand{\simhead}[1]{%
  \raisebox{-0.5\height}[17pt][17pt]{\shortstack{#1}}%
}

\begin{table*}[t]
\centering
\footnotesize
\setlength{\tabcolsep}{1.8pt}
\renewcommand{\arraystretch}{1.35}
\setlength{\aboverulesep}{0pt}
\setlength{\belowrulesep}{0pt}
\caption{Depth-only estimation on simulated, static scenes of the LS and FP datasets. The RoA criterion is mean relative depth error below 10\% of the true depth throughout the paper.}
\label{tab:sim}

\begin{lrbox}{\simtablebox}
\begin{threeparttable}
\begin{tabular}{
  @{}l<{\hspace{1.6em}} !{\vrule width 0.8pt}
  w{r}{3.2em}w{r}{3.6em}|w{r}{3.2em}w{r}{3.6em} !{\vrule width 0.8pt}
  c|c !{\vrule width 0.8pt}
  w{r}{3.2em}w{r}{3.6em}|w{r}{3.2em}w{r}{3.6em} !{\vrule width 0.8pt}
  w{c}{3.8em}|w{c}{3.8em} !{\vrule width 0.8pt}
  w{c}{6em}@{}
}
\toprule
\multirow{2}{*}[-5pt]{Methods}
& \multicolumn{4}{c!{\vrule width 0.8pt}}{
    \simhead{Mean Absolute Error (MAE) \hspace{0.6em}\\(cm)}}
& \multicolumn{2}{c!{\vrule width 0.8pt}}{\simhead{Range of Accuracy (RoA) \\ (m)\hspace{0.6em}}}
& \multicolumn{4}{c!{\vrule width 0.8pt}}{
    \makebox[0pt][c]{\simhead{Mean Relative Error\\within RoA (\%)}}}
& \multicolumn{2}{c!{\vrule width 0.8pt}}{
    \simhead{Working Range\hspace{0.6em}\\(m)}}
& \multirow{2}{*}[-5pt]{\shortstack{Estimated\\FLOPs/px\hspace{0.6em}}} \\
\cline{2-13}
& LS & Density & FP & Density
& LS & FP
& LS & Density & FP & Density
& LS & FP & \\
\midrule

Differential Parallax 
& 16.3 & \simpct{70.0}
& 9.0 & \simpct{70.0}
& [$\leq$0.30, 1.41]
& \underline{[$\leq$0.1, 2.43]}
& \simpct{6.5} & \simpct{81.9}
& \simpct{5.5} & \simpct{70.0}
& $>$1.11
& \underline{$>$2.33}
& \underline{770} \\

Focal Split (Original) ~\cite{luo2025focal}
& 38.1 & \simpct{70.0}
& 20.8 & \simpct{70.0}
& [$\leq$0.30, 0.79]
& [$\leq$0.1, 1.25]
& \simpct{\textbf{3.9}} & \simpct{68.2}
& \simpct{5.8} & \simpct{70.0}
& $>$0.49
& $>$1.15
& 780 \\

Focal Split (Refined) ~\cite{luo2025focal}
& 14.5 & \simpct{70.0}
& \underline{5.7} & \simpct{70.0}
& [$\leq$0.30, 1.54]
& [0.21, $\geq$2.5]
& \simpct{4.8} & \simpct{78.3}
& \simpct{\underline{3.4}} & \simpct{70.0}
& $>$1.24
& $>$2.29
& 780 \\

Focal Flow~\cite{alexander2018focal}
& 128.0 & \simpct{49.6}
& 124.7 & \simpct{54.0}
& Error $>$ 10\%
& Error $>$ 10\%
& \multicolumn{1}{c}{--} & \multicolumn{1}{c|}{--}
& \multicolumn{1}{c}{--} & \multicolumn{1}{c!{\vrule width 0.8pt}}{--}
& --
& --
& 1.1k \\

DfDW-LDFD~\cite{tang2017depth}
& 17.6 & \simpct{87.0}
& 11.0 & \simpct{19.8}
& [$\leq$0.30, 1.33]
& [0.30, 0.98]
& \simpct{6.3} & \simpct{95.4}
& \simpct{5.9} & \simpct{33.3}
& $>$1.03
& 0.68
& $\sim$16k \\

FD~\cite{takeda2013fusing}
& 27.6 & \simpct{97.9}
& 23.4 & \simpct{93.5}
& [0.53, 0.87]
& [0.60, 1.31]
& \simpct{8.5} & \simpct{99.4}
& \simpct{8.0} & \simpct{93.5}
& 0.34
& 0.71
& $\sim$2.6M \\

DFSI~\cite{li2010dual}
& 15.1 & \simpct{100.0}
& 21.7 & \simpct{91.3}
& \underline{[$\leq$0.30, 1.60]}
& [0.81, 1.43]
& \simpct{6.7} & \simpct{100.0}
& \simpct{4.7} & \simpct{91.3}
& \underline{$>$1.30}
& 0.62
& $\sim$50k \\

BM~\cite{konolige1998small_BM} 
& 14.3 & \simpct{49.7}
& 12.6 & \simpct{42.0}
& [$\leq$0.30, 1.28]
& [0.27, 1.39]
& \simpct{5.3} & \simpct{62.2}
& \simpct{4.7} & \simpct{56.4}
& $>$0.98
& 1.12
& \textbf{$\sim$500} \\

SGBM~\cite{hirschmuller2008stereo_SGBM}
& 29.5 & \simpct{85.7}
& 27.1 & \simpct{81.1}
& [0.62, 0.68]
& [0.58, 0.90]
& \simpct{5.9} & \simpct{99.9}
& \simpct{8.6} & \simpct{96.9}
& 0.06
& 0.32
& $\sim$2.3k \\

BM (same focus)~\cite{konolige1998small_BM}
& \underline{14.0} & \simpct{62.1}
& 8.2 & \simpct{57.6}
& [$\leq$0.30, 1.36]
& [$\leq$0.1, 2.37]
& \simpct{\underline{4.0}} & \simpct{76.3}
& \simpct{4.5} & \simpct{59.9}
& $>$1.06
& $>$2.27
& \textbf{$\sim$500} \\

SGBM (same focus)~\cite{hirschmuller2008stereo_SGBM}
& 26.9 & \simpct{90.1}
& 20.7 & \simpct{86.2}
& [$\leq$0.30, 0.77]
& [$\leq$0.1, 0.93]
& \simpct{4.5} & \simpct{99.0}
& \simpct{6.6} & \simpct{94.9}
& $>$0.47
& $>$0.83
& $\sim$2.3k \\

\midrule
Focal Shift
& \textbf{9.3} & \simpct{70.0}
& \textbf{2.3} & \simpct{70.0}
& \textbf{[$\leq$0.30, 1.89]}
& \textbf{[$\leq$0.1, $\geq$2.5]}
& \simpct{\underline{4.0}} & \simpct{74.5}
& \simpct{\textbf{1.8}} & \simpct{70.0}
& \textbf{$>$1.59}
& \textbf{$>$2.40}
& 820 \\

\bottomrule
\end{tabular}

\end{threeparttable}
\end{lrbox}
\ifdim\wd\simtablebox>\textwidth
  \noindent\resizebox{\textwidth}{!}{\usebox{\simtablebox}}%
\else
  \noindent\usebox{\simtablebox}%
\fi

\end{table*}
\endgroup

\paragraph{Baseline Methods.}
We compare Focal Shift with Focal Split~\cite{luo2025focal}, Focal Flow~\cite{alexander2018focal}, the local depth estimator of DfDW (DfDW-LDFD)~\cite{tang2017depth}, coded-aperture fusion (FD)~\cite{takeda2013fusing}, dual-focus stereo (DFSI)~\cite{li2010dual}, block matching (BM) and semi-global matching (SGBM)~\cite{konolige1998small_BM,hirschmuller2008stereo_SGBM} implemented by OpenCV \cite{opencv_library_implementation}, and differential parallax.

Without motion-induced displacement, differential parallax and Focal Split~\cite{luo2025focal} are special cases of Eq.~\ref{eq:target_motion_constraint_noZ} with $\dot Z_c=0$ and $\dot{\X}_c=0$, respectively. We evaluate Focal Split in its original two-capture mode and confidence implementations, and also with three-captures and $R^2$-based confidence (Eq.~\ref{eq:confidence}) for uniform configurations. The former is marked as `original' and the latter as `refined'. 

\paragraph{Depth Accuracy.}
Table~\ref{tab:sim} summarizes the simulation results. Methods with a confidence metric keep their 70\% most confident valid pixels per image, and methods with only a validity mask \cite{alexander2016focal,tang2017depth,konolige1998small_BM,hirschmuller2008stereo_SGBM} keep all accepted pixels. Focal Shift exhibits the lowest mean absolute error (MAE), at 9.3\,cm on LS and 2.3\,cm on FP, and the widest range of accuracy (RoA), defined as the longest contiguous depth interval with mean relative depth error below 10\%. Its working range is 1.59\,m on LS and over 2.40\,m on FP. Within these intervals, its mean relative depth error is 4.0\% on LS and 1.8\% on FP; the table also reports the retained density within each method's RoA. Focal Flow has no RoA under this criterion, while the other baselines have shorter working ranges than Focal Shift on both datasets.

\paragraph{Computational Efficiency.}
Focal Shift costs about 820 floating-point operations per pixel (FLOPs/px), close to Differential Parallax (770) and Focal Split (780). Unlike search-based methods \cite{tang2017depth,takeda2013fusing,li2010dual,konolige1998small_BM,hirschmuller2008stereo_SGBM}, Focal Shift computes depth without a disparity or depth search. 

\subsection{Joint Depth-Flow Estimation}
\label{sec:camera_motion}

\begingroup
\newsavebox{\motiontablebox}
\newcommand{\motionhead}[1]{%
  \raisebox{-0.5\height}[17pt][17pt]{\shortstack{#1}}%
}

\begin{table*}[t]
\centering
\footnotesize
\setlength{\tabcolsep}{1.8pt}
\renewcommand{\arraystretch}{1.35}
\setlength{\aboverulesep}{0pt}
\setlength{\belowrulesep}{0pt}
\caption{Depth and flow estimation on simulated, dynamic scenes of the LS dataset. Both Focal Shift and DfDW-LDFD require more computation than in Table~\ref{tab:sim} for flow estimation.}
\label{tab:camera_motion}

\begin{lrbox}{\motiontablebox}
\begin{threeparttable}
\begin{tabular}{
  @{}l<{\hspace{1.6em}} !{\vrule width 0.8pt}
  c|c|c !{\vrule width 0.8pt}
  c|c|c !{\vrule width 0.8pt}
  c|c|c !{\vrule width 0.8pt}
  c !{\vrule width 0.8pt}
  c !{\vrule width 0.8pt}
  c !{\vrule width 0.8pt}
  w{c}{6em}@{}
}
\toprule
\multirow{2}{*}[-5pt]{Methods}
& \multicolumn{3}{c!{\vrule width 0.8pt}}{\motionhead{Depth MAE\\(cm)}}
& \multicolumn{3}{c!{\vrule width 0.8pt}}{\motionhead{Flow EPE\\(px)}}
& \multicolumn{3}{c!{\vrule width 0.8pt}}{\motionhead{Density\\(\%)}}
& \multirow{2}{*}[-5pt]{\shortstack{Depth RoA \\(m)}}
& \multirow{2.1}{*}[-5pt]{\shortstack{Flow RoA\\(m)\\ EPE $< 0.5$px}}
& \multirow{2}{*}[-5pt]{\shortstack{Joint RoA\\(m)}}
& \multirow{2}{*}[-5pt]{\shortstack{Estimated\\FLOPs/px}} \\
\cline{2-10}
& Slow & Med. & Fast & Slow & Med. & Fast & Slow & Med. & Fast & & & & \\
\midrule
Focal Flow~\cite{alexander2018focal}
& 223.5 & 221.3 & 490.0
& \textbf{0.13} & \textbf{0.24} & 0.49
& 54 & 56 & 56
& -- & [0.50, 1.75] & -- & 1.1k \\
DfDW-LDFD~\cite{tang2017depth}
& 25.7 & 25.1 & 25.0
& 0.51 & 0.53 & 0.61
& 58 & 58 & 56
& [0.41, 0.91] & [0.40, 0.83] & [0.41, 0.83] & $\sim$100k \\
\midrule
Focal Shift (static offset)\tnote{*}
& \multicolumn{3}{c!{\vrule width 0.8pt}}{13.4}
& \multicolumn{3}{c!{\vrule width 0.8pt}}{--}
& \multicolumn{3}{c!{\vrule width 0.8pt}}{81}
& [$\leq$0.30, 1.56] & -- & -- & 2.0k \\
\hline
Focal Shift (ours)
& \textbf{16.3} & \textbf{15.9} & \textbf{16.2}
& 0.28 & 0.33 & \textbf{0.41}
& \textbf{78} & \textbf{75} & \textbf{65}
& \textbf{[$\leq$0.30, 1.32]} & \textbf{[0.49, 2.01]} & \textbf{[0.49, 1.32] } & 2.0k \\
\bottomrule
\end{tabular}
\begin{tablenotes}[flushleft]
\footnotesize
\setlength{\itemsep}{1pt}
\item[*] Focal Shift on static scenes with random lens offsets only.
\end{tablenotes}
\end{threeparttable}
\end{lrbox}
\ifdim\wd\motiontablebox>\textwidth
  \noindent\resizebox{\textwidth}{!}{\usebox{\motiontablebox}}%
\else
  \noindent\usebox{\motiontablebox}%
\fi
\end{table*}
\endgroup

To demonstrate Focal Shift's handling of motion-induced displacement, we further augment the LS dataset scenes with every layer moving with its velocity in random directions. Under the \textit{slow}, \textit{medium}, and \textit{fast} settings, objects move $0.25$, $0.5$, and $1$\,px per capture laterally at the median depth and $0.5$, $1$, and $2$\,mm per capture axially.

We further account for imperfect lens positioning, a practical concern also documented in mobile-camera optical image stabilization systems~\cite{kim2006fast,wang2017control}. We introduce random perturbations to the lens positions in our simulation. The lens positions for the two endpoint captures are perturbed by $\pm\bm o$, where $|o_x|,|o_y|\le1$\,px. For each scene, the lens position for the intermediate capture is displaced from the midpoint of the perturbed endpoint positions by a random offset $\bar{\bm o}$, where $|\bar o_x|,|\bar o_y|\le0.5$\,px.

Focal Shift follows Sec.~\ref{sec:acquisition} with the intermediate capture as the reference, i.e. $r=1$, as we continue to assume three captures, $I_0$, $I_1$, $I_2$. Eq.~\ref{eq:selfcal_pair_fit} on $(I_0,I_1)$ and $(I_2,I_1)$ gives the per-pixel displacements $\bm d_0(\x)$ and $\bm d_2(\x)$, which include the object motion and the lens offset. We then compensate the end captures with Eq.~\ref{eq:selfcal_displacement_compensation} and solve Eq.~\ref{eq:d3ls} for depth. We define optical flow as the per-frame displacement of each point. For Focal Shift, optical flow is $(\bm d_2-\bm d_0)/2$.

\begin{figure*}[t]
    \centering
    \includegraphics[width=\linewidth]{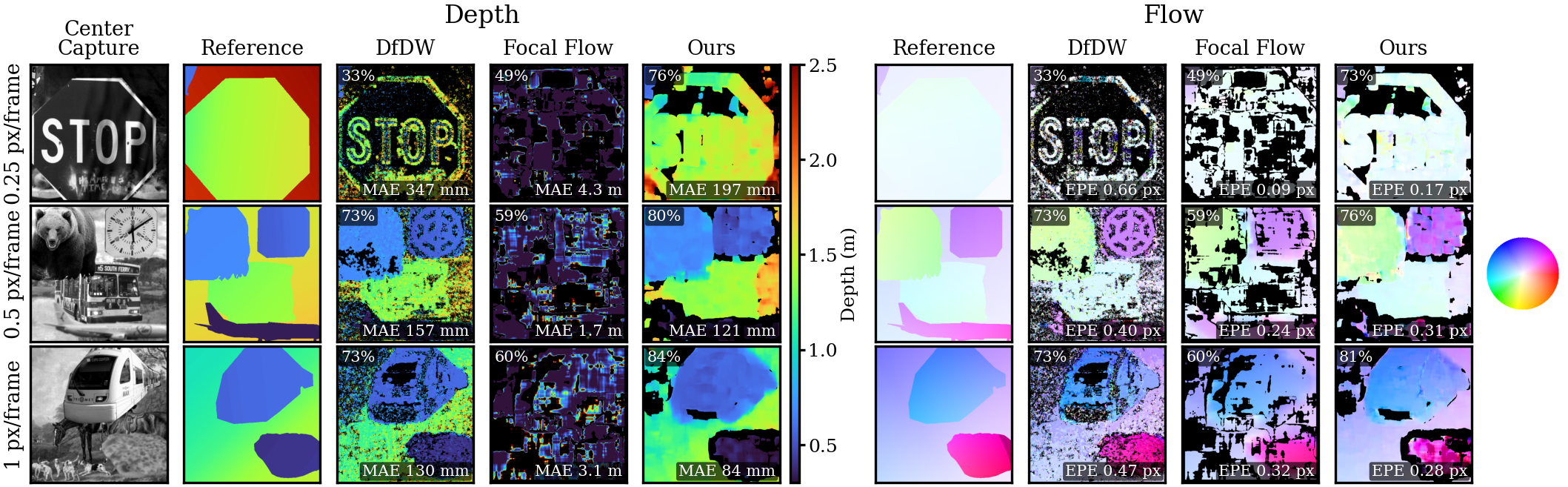}
    \caption{Focal Shift yields the lowest depth MAE. Depth and optical flow of DfDW-LDFD~\cite{tang2017depth}, Focal Flow~\cite{alexander2018focal}, and Focal Shift on synthetic scenes with moving objects. Rows from top to bottom show the slow, medium, and fast velocity levels (0.25, 0.5, and 1px per frame). Farther surfaces generally have less accurate depth. See \cref{sec:camera_motion} for an explanation of varying output densities.}
    \label{fig:sim_motion}
\end{figure*}

We compare the depth and flow estimation accuracies with Focal Flow (FF) \cite{alexander2018focal} and DfDW-LDFD \cite{tang2017depth}. Table~\ref{tab:camera_motion} summarizes the depth and flow accuracy of the three methods. Focal Shift keeps the depth MAE at 15.9--16.3\,cm across all three velocity levels, compared with 25.0--25.7\,cm for DfDW-LDFD and 221.3--490.0\,cm for FF. For Focal Shift, we keep windows with $C\ge0.5$ (Eq.~\ref{eq:confidence}) and assemble the depth map over a $5\times5$ neighborhood (Sec.~\ref{sec:acquisition}), which retains 65--78\% of pixels; FF and DfDW-LDFD retain 54--58\% with their own validity filters. FF is accurate in estimating optical flow, but its depth estimates are sensitive to noise and have large errors. DfDW-LDFD has larger depth and flow errors than Focal Shift at all velocity levels, partly due to quantization error as it uses a dense depth search \cite{tang2017depth}. Fig.~\ref{fig:sim_motion} shows example depth and flow maps on LS scenes. We also ran Focal Shift on static scenes with only the lens offset, using the procedure in Sec.~\ref{sec:acquisition}. It reached a depth MAE of 13.4\,cm, demonstrating that Focal Shift tolerates lens misalignment in camera setup after each capture.

\section{Real World Experiments}
\label{sec:real_world}

\subsection{Prototype Camera System}
\label{secsec:prototype}

\begin{figure}[t]
    \centering
    \includegraphics[width=0.9\linewidth]{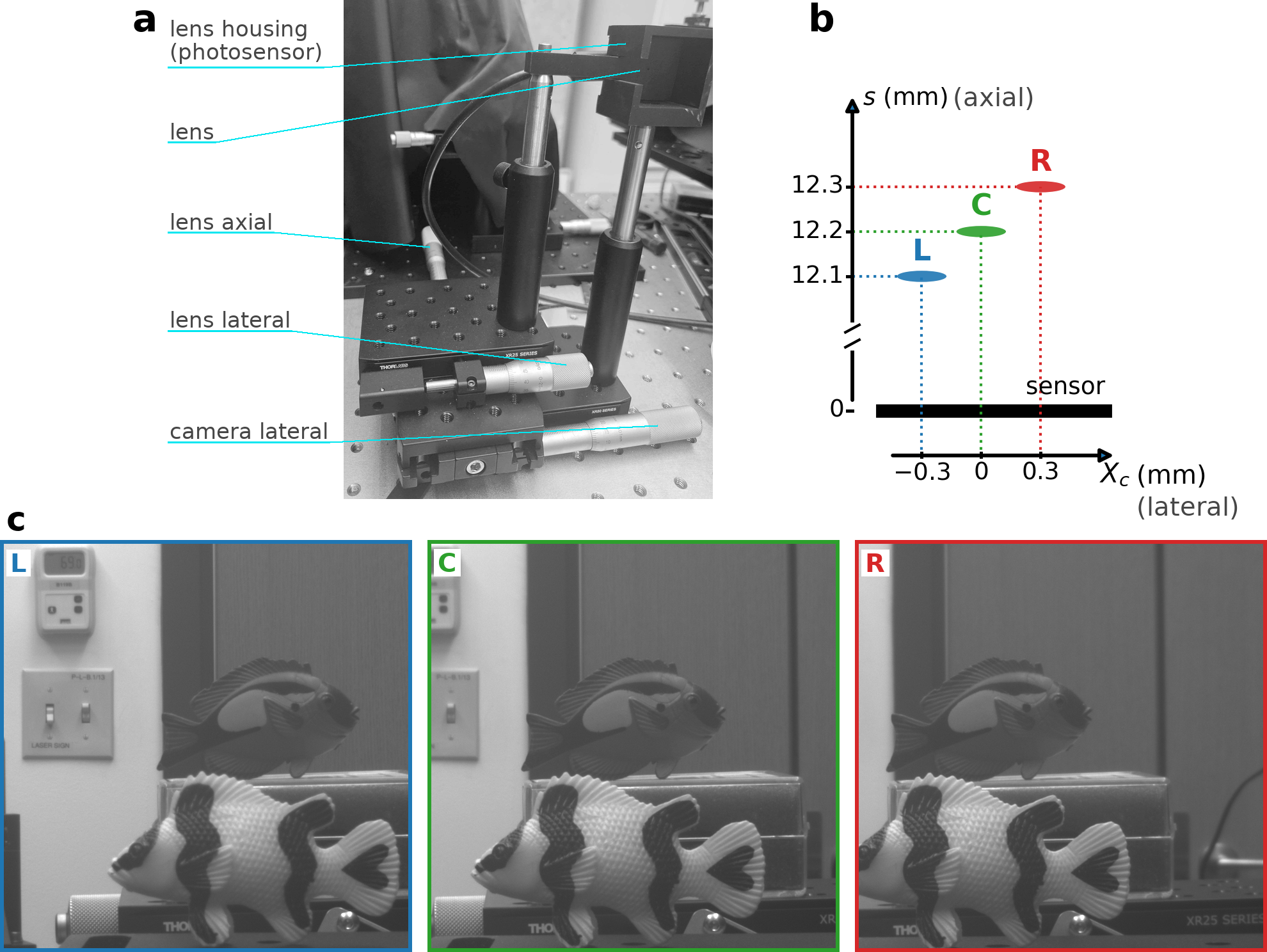}
    \caption{Proof-of-concept Focal Shift prototype. \textbf{a-b.} Micrometers position a single lens laterally and axially in front of a fixed photosensor to acquire the three views $L$, $C$, and $R$ sequentially. \textbf{c.} An example three-shot capture, exhibiting differential parallax and defocus.}
    \label{fig:prototype}
\end{figure}

We built a proof-of-concept prototype using a single lens camera as shown in Fig.~\ref{fig:prototype}, with the setup adapted from \cite{luo2026d3s}. Micrometers control the lateral and axial positions of the lens relative to a fixed photosensor. Lateral lens displacement changes the viewpoint and introduces differential parallax, while axial displacement changes the lens--sensor distance and produces differential defocus. The focal length and aperture remain fixed throughout acquisition. The full list of parts of the setup is provided in supplementary material.

As in the simulation in Sec.~\ref{sec:sim_compare}, we use a three-shot setup ($N=3$). The three captures are denoted as $L$, $C$, $R$, corresponding to sensor distances of roughly 12.1\,mm, 12.2\,mm, and 12.3\,mm, respectively, such that $s_0=12.2$\,mm and $\dot{s}=0.1$\,mm. The lens center moved laterally by $|\dot{\X}_c|=0.3$\,mm between every two adjacent captures. We choose a lens of 2\,mm diameter and 12\,mm focal length, and a photosensor with pixel pitch $p=2\,\mu$m. The effective aperture scale of the lens was roughly $A\in(0.20,0.25)$\,mm, as we compute in supplementary.

\subsection{Calibration and Implementation}
\label{secsec:calibration}
We calibrate the prototype on captures of a front-parallel textured board translated along a linear slide to known distances $Z$. For each known depth, we take three captures, $I_L$, $I_C$, and $I_R$, representing the left, center and right captures, respectively.
On the captured triple, we first perform a rectification process to align the magnification and rotation of  $I_L$ and $I_R$ to $I_C$.
Then, we find a least-squares solution of $c_1$, $c_2$, $c_3$, and $c_4$ from
\begin{equation}
  \dot{I}=c_1 u I_x + c_2 u\nabla^2 I + c_3 \nabla^2 I + c_4 \nabla^2 Q,
  \label{eq:real_coefficient_fit}
\end{equation}
where $u=1/Z$, and $I$ and $Q$ are computed from $(I_L,I_C,I_R)$. We provide the full rectification and calibration process in supplementary material.

\begin{figure}[t]
    \centering
    \includegraphics[width=\linewidth]{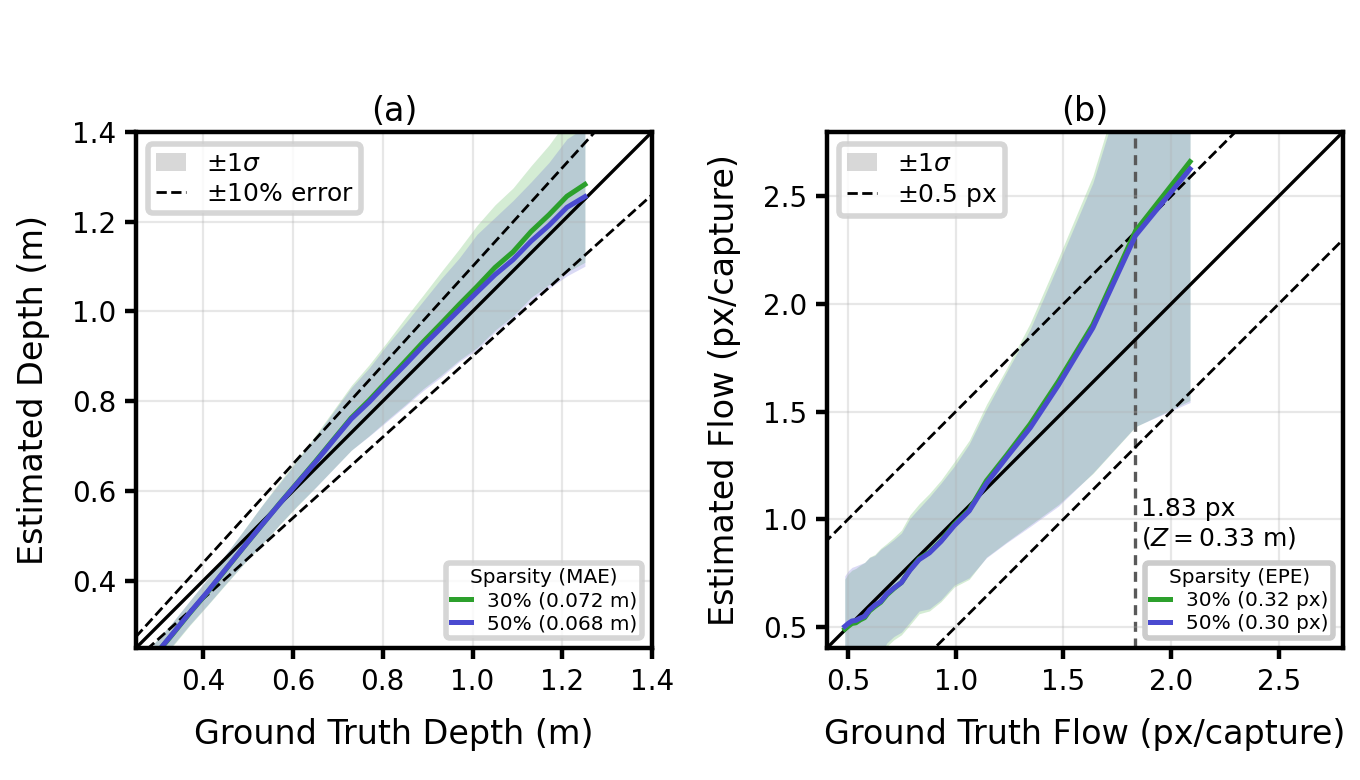}
    \caption{Averaged depth and flow estimates of the prototype on six front-parallel textures translated laterally between captures, each evaluated with the coefficients calibrated on other textures. (a) Estimated vs.\ ground truth depth. (b) Estimated vs.\ ground truth optical flow, in magnitude.}
    \label{fig:real_depth_flow_acc}
\end{figure}

\subsection{Depth and Flow Accuracy}
\label{secsec:depth_flow_acc}
We evaluate the joint depth and flow estimation of our prototype on six front-parallel textures placed at ground-truth depths from 0.29\,m to 1.25\,m in increments of 4\,cm. At each depth, we capture each texture twice: once static, and once translated laterally by $\delta=0.1$\,mm between consecutive captures, which yields a ground-truth flow of $s_0\delta/(pZ)$ pixels per capture. The static captures serve to calibrate $c_{1:4}$ with Eq.~\ref{eq:real_coefficient_fit} within a $861\times 861$ crop centered on the vanishing point of the slide translation. We evaluate each laterally translated texture with the coefficients calibrated on other static textures. Fig.~\ref{fig:real_depth_flow_acc} plots, at each depth, the mean depth and flow over all pixels of the six translated textures, where sparsity denotes the fraction of pixels with the lowest depth confidence removed. At 30\% and 50\% sparsity, the average depth estimates stay within 10\% error at all depths except the three nearest, 0.29\,m, 0.33\,m, and 0.37\,m, with an MAE of 0.072\,m and 0.068\,m over the whole range. The mean flow stays within 0.5\,px of the ground truth up to a ground-truth flow of 1.83\,px per capture ($Z=0.33$\,m). Beyond this point, i.e., at depths below 0.33\,m, the error in flow continues to grow, as expected from the differential relationships our method relies on. The overall flow EPE in Fig.~\ref{fig:real_depth_flow_acc}(b) is 0.32\,px per capture at 30\% sparsity.

\subsection{Real-World Depth and Flow Maps}
\label{secsec:realmaps}
\begin{figure}[t]
  \centering
    \includegraphics[width=\linewidth]{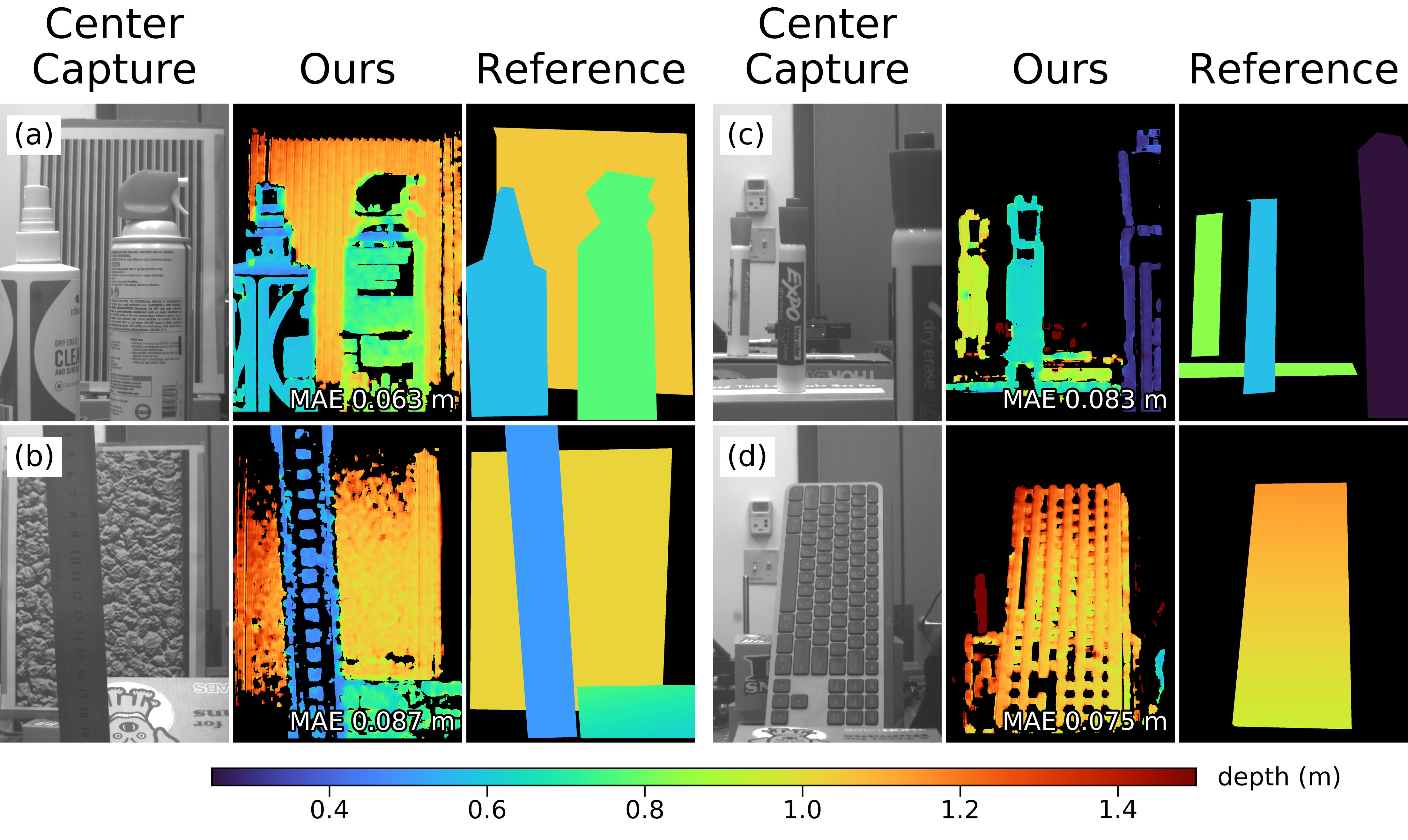}
  \caption{Real-world static scenes captured by the prototype. Focal Shift has produced accurate depth maps.}
  \label{fig:real-world}
\end{figure}

Fig.~\ref{fig:real-world} shows Focal Shift depth maps of four static scenes captured by the prototype, alongside reference depth maps built from measured object distances. We calibrate on all front-parallel scenes using Eq.~\ref{eq:real_coefficient_fit}. With $5\times 5$ depth assembly (Eq.~\ref{eq:depth_map_visualization}), our prototype produces dense depth estimates over textured areas. The bottles in Fig.~\ref{fig:real-world}(a) and the ruler in (b) are separated from the background at sharp depth boundaries. Scene (c) spans a larger depth range, from a bottle at 0.3\,m to markers at 0.8\,m, and (d) shows a depth ramp. We note that depth estimates are less accurate along certain horizontal edges, where the horizontal gradient $I_x$ vanishes and depth relies on the differential defocus cue alone.

\begin{figure}[t]
  \centering
    \includegraphics[width=\linewidth]{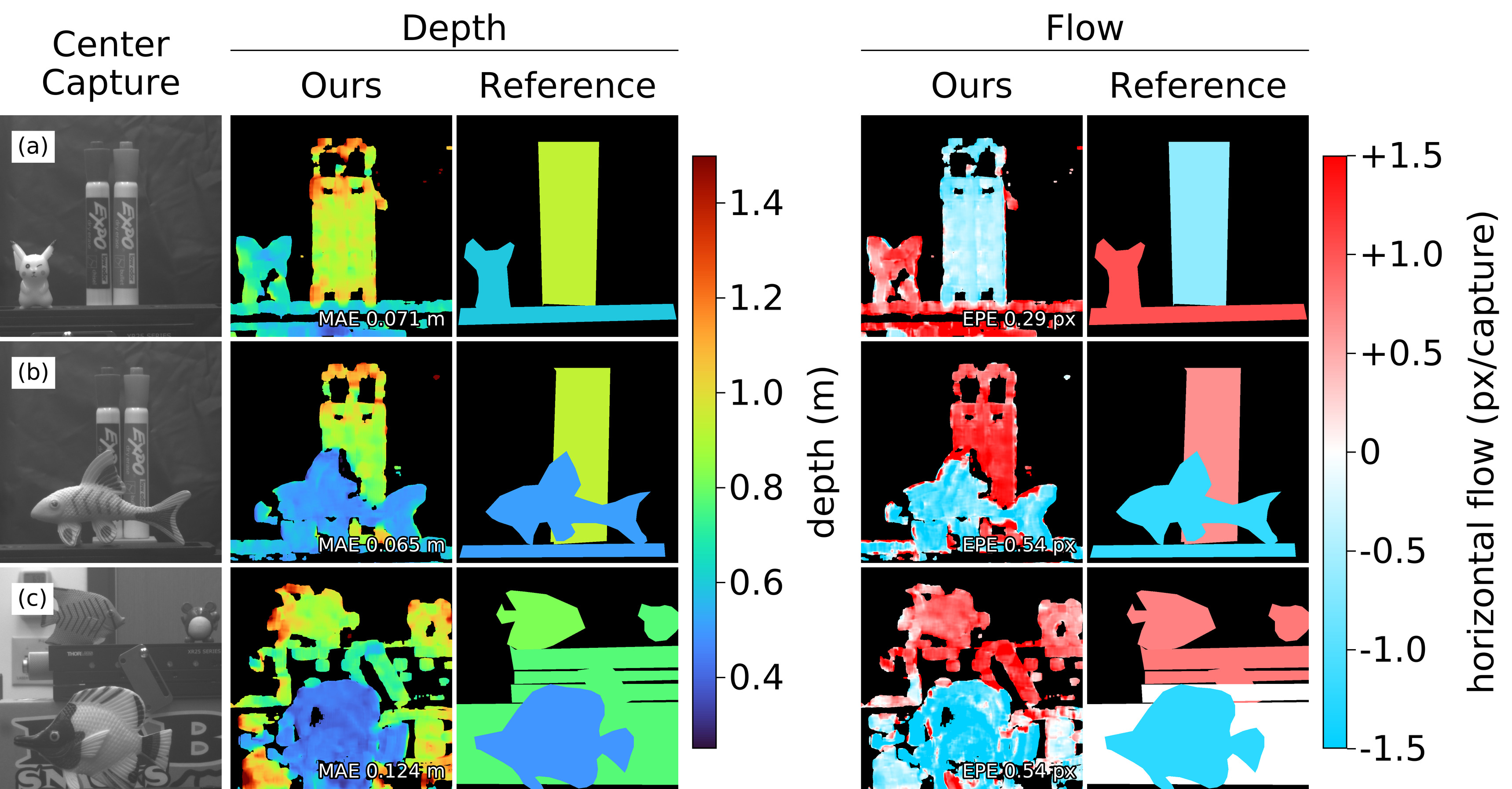}
  \caption{Real-world scenes captured while there is relative motion between objects and camera.}
  \label{fig:real-motion}
\end{figure}

Fig.~\ref{fig:real-motion} shows depth and flow maps jointly estimated by the prototype on scenes in which the camera stays fixed and objects mounted on separate translation stages move laterally between captures. We use the coefficients $c_{1:4}$ calibrated on the front-parallel scenes in Sec.~\ref{secsec:depth_flow_acc} and the procedure of Sec.~\ref{sec:acquisition} with per-pixel motion-induced displacements. Each panel shows a $1008\times1008$ window around the vanishing point of the slide translation for visualization purposes, which extends beyond the $861\times861$ region used for calibration, and since the ideal coefficients may vary across the field of view, the estimates are less accurate away from the vanishing point given the calibration. In all scenes, the estimated depth and flow are generally consistent with the reference. 

\section*{LLM Usage Statement}

During this work, we used Claude Code, ChatGPT, and Codex to discuss and refine research ideas; assist with code development, debugging, and implementation; draft, revise, and polish manuscript text, including language and grammar editing; and assist with figure creation and revision, including visualization code, layouts, and graphical elements. 
AI-generated suggestions and outputs were reviewed, revised, and verified by the authors before incorporation into the work. The authors take full responsibility for the originality, accuracy, integrity, and reproducibility of the research and for all submitted text, code, figures, results, and citations.

{
    \small
    \bibliographystyle{ieeenat_fullname}
    \bibliography{egbib}
}

\clearpage
\onecolumn
\setcounter{page}{1}
\renewcommand{\thepage}{S\arabic{page}}
\begin{center}
\textbf{\fontsize{14}{16.8}\selectfont Focal Shift: Depth from Differential Parallax and Defocus}\\
\vspace{0.1in}
\fontsize{14}{16.8}\selectfont Supplementary Material
\vspace{0.1in}
\end{center}

\setcounter{section}{0}
\setcounter{figure}{0}
\setcounter{table}{0}
\setcounter{equation}{0}
\renewcommand{\thesection}{S\arabic{section}}
\renewcommand{\thefigure}{S\arabic{figure}}
\renewcommand{\thetable}{S\arabic{table}}
\renewcommand{\theequation}{S\arabic{equation}}
\renewcommand{\theHsection}{supp.\arabic{section}}
\renewcommand{\theHfigure}{supp.\arabic{figure}}
\renewcommand{\theHtable}{supp.\arabic{table}}
\renewcommand{\theHequation}{supp.\arabic{equation}}

This supplementary material contains an analysis of the finite-difference weights and the displacement model of Sec.~\ref{sec:acquisition} (Secs.~\ref{supp:fd_weights} and~\ref{supp:identifiability}), the prototype hardware (Sec.~\ref{supp:hardware}), the calibration procedure (Sec.~\ref{sec:calibration_procedure}), the synthetic data and baseline implementations (Sec.~\ref{supp:synthetic}), the computational cost (Sec.~\ref{supp:flops}), and additional real-world depth and flow maps (Sec.~\ref{supp:real_maps}).

\section{Finite-Difference Weights}
\label{supp:fd_weights}
The constraint of Eq.~\ref{eq:target_motion_constraint_noZ} relates derivatives taken at the single instant $t=0$, which we take as the time of the reference capture, i.e., $t_r=0$ and $t_{ir}=t_i$, and Eq.~\ref{eq:selfcal_displacement_compensation} replaces them by finite differences over the $N$ captures. We define the residual of Eq.~\ref{eq:selfcal_depth} at the true depth as
\begin{equation}
    e=W-\frac{1}{Z}V,
    \label{eq:supp_fd_error}
\end{equation}
where $W$ and $V$ are as defined in Eq.~\ref{eq:selfcal_depth}. Without noise and with exact displacements, $e$ comes only from the finite differences. In this section, we demonstrate our approach to selecting the weights to reduce the residual $e$.

\paragraph{Bias error.}
We write Eq.~\ref{eq:target_motion_constraint_noZ} at capture $i$ as $(\partial_tI)_i=\mathcal A_iI_i$, where $I_i=I(\bm{x};t_i)$, $(\partial_tI)_i=\partial_tI(\bm{x};t)\big|_{t=t_i}$, and $\mathcal A_i=\bm v_1^\top\nabla-v_2^{(i)}\nabla^2$ is a linear operator whose $v_2^{(i)}$ contains the focus distance $Z_f^{(i)}$ of that capture. With the finite differences of Eq.~\ref{eq:selfcal_displacement_compensation}, the residual is $e=\sum_i\lambda_iI_i-\sum_iw_i\mathcal A_iI_i=\sum_i\lambda_iI_i-\sum_iw_i(\partial_tI)_i$. Expanding $I_i$ and $(\partial_tI)_i$ about $t=0$, where $\partial_t^kI$ denotes the $k$-th derivative at $t=0$, gives
\begin{equation}
    \sum_i\lambda_iI_i=\sum_{k\geq0}\frac{1}{(k+1)!}\Big(\sum_i\lambda_it_i^{k+1}\Big)\partial_t^{k+1}I,
    \qquad
    \sum_iw_i(\partial_tI)_i=\sum_{k\geq0}\frac{1}{k!}\Big(\sum_iw_it_i^k\Big)\partial_t^{k+1}I,
\end{equation}
where the first identity uses $\sum_i\lambda_i=0$. Hence
\begin{equation}
    e=\sum_{k\geq0}\Big(\frac{1}{(k+1)!}\sum_i\lambda_it_i^{k+1}-\frac{1}{k!}\sum_iw_it_i^k\Big)\partial_t^{k+1}I.
    \label{eq:supp_fd_expansion}
\end{equation}
The term $e$ enters the constraint as an error and biases the inverse depth fitted by Eq.~\ref{eq:d3ls}, which is not absorbed by the $R^2$ confidence. By Eq.~\ref{eq:supp_fd_expansion}, $e$ vanishes to $n^{\mathrm{th}}$ order if, for $k<n$,
\begin{equation}
    \frac{1}{(k+1)!}\sum_i\lambda_it_i^{k+1}=\frac{1}{k!}\sum_iw_it_i^k.
    \label{eq:supp_order_condition}
\end{equation}
For $k=0$ and $k=1$, Eq.~\ref{eq:supp_order_condition} holds if the weights satisfy $\sum_iw_i=1$, $\sum_iw_it_i=0$ (Sec.~\ref{sec:acquisition}) and $\lambda=(-\frac{1}{2},\frac{1}{2})$ with $t=(-1,1)$ for $N=2$, and $\lambda=(-\frac{1}{2},0,\frac{1}{2})$ with $t=(-1,0,1)$ for $N=3$. Table~\ref{tab:supp_fd_weights} compares the leading terms of $e$ under several choices of weights $w$. The Simpson weights $w=(1/6,4/6,1/6)$, named after Simpson's rule for numerical integration, give the least error among these weights for $N=3$, reducing it to fourth order. We therefore adopt them in Sec.~\ref{sec:simulation} and Sec.~\ref{sec:real_world}. For an odd number $N>3$ of captures at uniformly spaced $t_i\in[-1,1]$ (Sec.~\ref{sec:sim_complementarity}), we use $\lambda_i=t_i/\sum_jt_j^2$ and the Simpson-like weights
\begin{equation}
    w_i=\begin{cases}\dfrac23, & t_i=0,\\[4pt] \dfrac{t_i^2}{3\sum_jt_j^2}, & t_i\neq0,\end{cases}
    \label{eq:supp_w_general}
\end{equation}
which reduce to $(\tfrac16,\tfrac46,\tfrac16)$ for $N=3$. They satisfy Eq.~\ref{eq:supp_order_condition} up to $k=3$ for every $N$, so the leading term of $e$ remains fourth order, $-\frac{1}{180}\frac{\sum_it_i^6}{\sum_it_i^2}\partial_t^5I$.

\begin{table}[!t]
\centering
\small
\renewcommand{\arraystretch}{1.35}
\setlength{\tabcolsep}{1.8pt}
\caption{Leading term of the residual $e$ (Eq.~\ref{eq:supp_fd_error}). $\sum_iw_i^2$, $\sum_i\lambda_i^2$ and $\sum_iw_i^2t_i^2$ scale the input noise variances of the spatial, temporal and focus terms, respectively, and $\sum_i\lambda_iw_it_i$ scales the input noise covariance between the temporal and focus terms; $\to$ gives the limit as $N\to\infty$.}
\label{tab:supp_fd_weights}
\newlength{\fdtablewidth}
\setlength{\fdtablewidth}{\dimexpr\linewidth-14\tabcolsep\relax}
\begin{tabular}{@{}
    w{l}{0.09\fdtablewidth}w{c}{0.11\fdtablewidth}w{l}{0.17\fdtablewidth}
    w{c}{0.17\fdtablewidth}
    w{c}{0.10\fdtablewidth}w{c}{0.10\fdtablewidth}
    w{c}{0.10\fdtablewidth}w{c}{0.16\fdtablewidth}@{}}
\toprule
\multirow{4}{*}{Captures} & \multirow{4}{*}{$w$} & \multirow{4}{*}{Used by}
& \multirow{4}{*}{\shortstack{Leading term\\of $e$}}
& \multicolumn{4}{c@{}}{Noise coefficient} \\
\cmidrule(l){5-8}
& & & & $\sum_iw_i^2$ & $\sum_i\lambda_i^2$ & $\sum_iw_i^2t_i^2$ & $\sum_i\lambda_iw_it_i$ \\
& & & & Spatial & Temporal & Focus & Temporal--focus \\
& & & & & & & covariance \\
\midrule
\rule[-2.2ex]{0pt}{6ex}$N=2$ & $(\tfrac12,\tfrac12)$ & \makecell[l]{Focal Track~\cite{guo2017focal}\\Focal Split~\cite{luo2025focal}} & $-\tfrac13\,\partial_t^3I$ & $\tfrac12$ & $\tfrac12$ & $\tfrac12$ & $\tfrac12$ \\
\rule[-2.2ex]{0pt}{6ex}$N=3$ & $(0,1,0)$ & Focal Flow~\cite{alexander2018focal} & $+\tfrac16\,\partial_t^3I$ & $1$ & $\tfrac12$ & $0$ & $0$ \\
\rule[-2.2ex]{0pt}{6ex}$N=3$ & $(\tfrac13,\tfrac13,\tfrac13)$ & & $-\tfrac16\,\partial_t^3I$ & $\tfrac13$ & $\tfrac12$ & $\tfrac29$ & $\tfrac13$ \\
\rule[-2.2ex]{0pt}{6ex}$N=3$ & $(\tfrac16,\tfrac46,\tfrac16)$ & Focal Shift & $-\tfrac1{180}\,\partial_t^5I$ & $\tfrac12$ & $\tfrac12$ & $\tfrac1{18}$ & $\tfrac16$ \\
\rule[-2.2ex]{0pt}{6ex}Odd $N>3$ & Eq.~\ref{eq:supp_w_general} & \makecell[l]{Focal Shift\\(Sec.~\ref{sec:sim_complementarity})} & $-\tfrac1{180}\tfrac{\sum_it_i^6}{\sum_it_i^2}\,\partial_t^5I$ & $\to\tfrac49$ & $\to0$ & $\to0$ & $\to0$ \\
\bottomrule
\end{tabular}
\end{table}

\paragraph{Effect of noise.}
We now analyze how the weights $\lambda$ and $w$ affect the noise in $e$. A real capture adds sensor noise $n_i$ to $I_i$, which we model as independent and identical across captures with variance $\sigma_n^2$. Substituting $I_i+n_i$ for $I_i$ in $e$ adds the noise term
\begin{equation}
    e_n=\sum_i\lambda_in_i-\sum_iw_i\mathcal B_i*n_i ,
    \label{eq:supp_fd_noise}
\end{equation}
where $\mathcal B_i=\bm v_1^\top\mathcal D-v_2^{(i)}\mathcal L$ is the discrete counterpart of $\mathcal A_i$, with the first-order and second-order difference filters $\mathcal D$ and $\mathcal L$ of Eq.~\ref{eq:selfcal_displacement_compensation} in place of $\nabla$ and $\nabla^2$. To first order, $1/Z_f^{(i)}=\rho-1/(s_0+t_i\dot s)\approx1/Z_f+t_i\dot s/s_0^2$ with $1/Z_f=\rho-1/s_0$. Thus, the focus change makes $\mathcal B_i=\mathcal B+t_i\big(\tfrac{A\dot s}{ps_0}\big)^2\mathcal L$, where $\mathcal B=\bm v_1^\top\mathcal D-v_2\mathcal L$ is $\mathcal B_i$ with the focal plane $Z_f$. Eq.~\ref{eq:supp_fd_noise} then becomes
\begin{equation}
    e_n=\sum_i\lambda_in_i-\mathcal B*\sum_iw_in_i-\big(\tfrac{A\dot s}{ps_0}\big)^2\mathcal L*\sum_iw_it_in_i ,
\end{equation}
whose three terms we call the temporal, spatial and focus terms, respectively. For symmetric $w$ and antisymmetric $\lambda$, $\sum_i\lambda_iw_i=\sum_iw_i^2t_i=0$, which removes the cross terms of the spatial term with the temporal and focus terms, and
\begin{equation}
\begin{aligned}
    \mathrm{Var}(e_n)=&\underbrace{\Big(\sum_i\lambda_i^2\Big)\sigma_n^2}_{\text{temporal}}+\underbrace{\Big(\sum_iw_i^2\Big)\mathrm{Var}(\mathcal B*n)}_{\text{spatial}}+\underbrace{\Big(\frac{A\dot s}{ps_0}\Big)^4\Big(\sum_iw_i^2t_i^2\Big)\mathrm{Var}(\mathcal L*n)}_{\text{focus}}\\
    &\underbrace{-2\Big(\frac{A\dot s}{ps_0}\Big)^2\Big(\sum_i\lambda_iw_it_i\Big)\mathrm{Cov}(n,\mathcal L*n)}_{\text{temporal--focus covariance}},
\end{aligned}
    \label{eq:supp_noise_var}
\end{equation}
where $n$ is the sensor noise of a single capture, i.e., any one of the $n_i$, which are identically distributed. The four sums over $i$ depend only on the weights and are listed in Table~\ref{tab:supp_fd_weights}. At $N=3$, the Simpson weights give the same temporal and spatial factors as two captures, $\sum_i\lambda_i^2=\sum_iw_i^2=\tfrac12$, and smaller focus and covariance factors, $\tfrac1{18}$ and $\tfrac16$ instead of $\tfrac12$. For odd $N>3$ with the weights of Eq.~\ref{eq:supp_w_general}, the weights of the non-center captures spread over more images, so $\sum_iw_i^2$ decreases toward $(\tfrac23)^2=\tfrac49$, the value of the center capture alone, while $\sum_i\lambda_i^2=1/\sum_jt_j^2$, $\sum_iw_i^2t_i^2$ and $\sum_i\lambda_iw_it_i$ vanish as $N\to\infty$.

\paragraph{Implementation in Fig.~\ref{fig:cue_complementarity}a.}
Fig.~\ref{fig:cue_complementarity}a evaluates $N$ captures at uniformly spaced $t_i\in[-1,1]$ with the weights $\lambda$ and $w$ above, but differs from Eq.~\ref{eq:selfcal_depth} in how it accounts for the focus change across captures. Instead of the focus distance $Z_f^{(i)}$ of each capture, $V$ and $W$ use the focal plane $Z_f$ at $t=0$ for all captures. In this paragraph, we use the continuous operators $\mathcal A_i=\bm v_1^\top\nabla-v_2^{(i)}\nabla^2$, whose $v_2^{(i)}$ contains the focus distance $Z_f^{(i)}$ of capture $i$, and $\mathcal A=\bm v_1^\top\nabla-v_2\nabla^2$, which is $\mathcal A_i$ with the focal plane $Z_f$. To compensate, the center capture $I_0$ at $t=0$ is replaced in $\sum_iw_iI_i$ by
\begin{equation}
    \tilde I_0=\frac{\sum_{t_i>0}t_i^2\,(g_i*I_0)}{\sum_{t_i>0}t_i^2},
    \label{eq:supp_compensate_center}
\end{equation}
where $g_i$ is a Gaussian kernel of standard deviation $\sqrt{\tfrac12(\sigma_{-i}^2+\sigma_{i}^2)-\sigma_0^2}$, and $\sigma_{-i}$, $\sigma_0$ and $\sigma_i$ are the defocus blurs at $t=-t_i$, $0$ and $t_i$. Since the simulation implementation uses $\dot \rho=\dot s/s_0^2$ instead of $\dot s$ to equivalently generate defocus change, Eq.~\ref{eq:defocus_scale} gives $\sigma_{\pm i}=\sigma_0\mp\frac{As_0}{p}\dot\rho\,t_i$, and
\begin{equation}
\begin{aligned}
    \sqrt{\tfrac12(\sigma_{-i}^2+\sigma_{i}^2)-\sigma_0^2}&=\sqrt{\tfrac12\Big[\big(\sigma_0+\tfrac{As_0}{p}\dot\rho\,t_i\big)^2+\big(\sigma_0-\tfrac{As_0}{p}\dot\rho\,t_i\big)^2\Big]-\sigma_0^2}\\
    &=\frac{As_0}{p}|\dot\rho|\,t_i=|\sigma_i-\sigma_0|.
\end{aligned}
\end{equation}
Substituting $g_i*I_0\approx I_0+\tfrac12(\sigma_i-\sigma_0)^2\nabla^2I_0$ and $(\sigma_i-\sigma_0)^2=\big(\tfrac{As_0}{p}\dot\rho\big)^2t_i^2$ into Eq.~\ref{eq:supp_compensate_center}, with $w_0=\tfrac23$ and $\frac{\sum_{t_i>0}t_i^4}{3\sum_{t_i>0}t_i^2}=\sum_iw_it_i^2$ by Eq.~\ref{eq:supp_w_general}, gives
\begin{equation}
    \sum_{t_i\neq0}w_i\mathcal AI_i+w_0\mathcal A\tilde I_0\approx\sum_iw_i\mathcal AI_i+\Big(\frac{As_0}{p}\dot\rho\Big)^2\Big(\sum_iw_it_i^2\Big)\mathcal A\nabla^2I_0.
    \label{eq:supp_expand_center_compenstate}
\end{equation}
With the per-capture focus distances instead, $1/Z_f^{(i)}=1/Z_f+t_i\dot\rho$ holds exactly for the optical-power change of the simulation, so $\mathcal A_i=\mathcal A+t_i\big(\tfrac{As_0}{p}\dot\rho\big)^2\nabla^2$, and $I_i\approx I_0+t_i\mathcal AI_0$ gives
\begin{equation}
    \sum_iw_i\mathcal A_iI_i\approx\sum_iw_i\mathcal AI_i+\Big(\frac{As_0}{p}\dot\rho\Big)^2\Big(\sum_iw_it_i^2\Big)\nabla^2\mathcal AI_0,
    \label{eq:supp_expand_all}
\end{equation}
where $\sum_iw_it_i=0$ removes the term in $I_0$. The right-hand sides of Eq.~\ref{eq:supp_expand_center_compenstate} and Eq.~\ref{eq:supp_expand_all} are therefore equal. Thus, for the image signal, using $Z_f$ for all captures with Eq.~\ref{eq:supp_compensate_center} matches the per-capture focus distances up to second order in $t_i$. For the noise, since $W$ uses $Z_f$ for all captures, $e_n$ has no focus term, and the blur $g_i$ smooths the noise of the center capture. Eq.~\ref{eq:supp_noise_var} therefore applies to Fig.~\ref{fig:cue_complementarity}a without the focus and covariance terms and with a slightly smaller spatial noise term. All other experiments (Secs.~\ref{sec:sim_compare} and~\ref{sec:real_world}) use $Z_f^{(i)}$ as in Eq.~\ref{eq:selfcal_depth}.

\section{Joint Optical Flow and Depth Estimation}
\label{supp:identifiability}

Focal Shift acquires $N$ images $\{I_i\}$ at times $\{t_i\}$ and chooses $I_r$ as the reference. For each $i\ne r$, let $t_{ir}=t_i-t_r$ and let $\bm d_i(\x)$ denote the per-pixel motion-induced displacement of image content in $I_i$ relative to $I_r$, beyond optical parallax. The reference has $\bm d_r(\x)=\bm 0$. In the pairwise fit between $I_i$ and $I_r$ (Eq.~\ref{eq:selfcal_pair_fit}), the vector coefficient multiplying the spatial image gradient $I_{\x}$ is
\begin{equation}
    \bm v_{1,i}(\x)=\frac{s_0}{pZ(\x)}\dot{\X}_c-\frac{\bm d_i(\x)}{t_{ir}}.
    \label{eq:supp_gradient_coefficient}
\end{equation}
The first term is the lens-induced parallax per unit time, and the second is the signed contribution of motion-induced displacement per unit time. We analyze how constraints on $\bm d_i(\x)$ allow this coefficient to provide depth information. Our implementation uses the global-displacement constraint on static scenes.

\paragraph{Global displacement.} When the displacement is one image translation shared by all pixels of a capture, e.g., a lens-positioning offset as observed in our prototype, we estimate $\bm d_i$ as the median of the pair-fit displacements (Sec.~\ref{sec:acquisition}). After compensation with the median $\hat{\bm d}_i$, the image change that enters Eq.~\ref{eq:selfcal_depth} contains the parallax and the residual displacement after compensation,
\begin{equation}
    \frac{s_0}{pZ(\x)}\dot{\X}_c^\top I_{\x}+\frac{(\hat{\bm d}_i-\bm d_i)^\top}{t_{ir}}I_{\x},
\end{equation}
so Eq.~\ref{eq:d3ls} fits a single inverse depth to parallax and defocus jointly. This is the setting in which combining the two cues improves depth accuracy (Table~\ref{tab:sim}, Sec.~\ref{sec:sim_complementarity}).

\paragraph{Per-pixel displacement with constraint on its magnitude.}
When objects move independently but slowly, we may assume an upper bound on the motion-induced displacement along the baseline, $|d_{i,x}(\x)/t_{ir}|\le\delta$, where $d_{i,x}$ is the component of $\bm{d}_i$ along the baseline (horizontal) direction. Assuming the lens shifts in the horizontal direction, i.e., $|\dot{\X}_{c}|=|\dot{X}_{c,x}|$, the bound corresponds, for $\dot X_{c,x}>0$, to 
\begin{equation}
    \frac{1}{Z(\x)}\in\left[\frac{p\,(v_{1,i,x}(\x)-\delta)}{s_0\dot X_{c,x}},\ \frac{p\,(v_{1,i,x}(\x)+\delta)}{s_0\dot X_{c,x}}\right],
    \label{eq:supp_depth_interval}
\end{equation}
an interval of width $2p\delta/(s_0|\dot X_{c,x}|)$, where $v_{1,i,x}(\x)=\frac{s_0\dot X_{c,x}}{p Z(\x)}-d_{i,x}(\x)/t_{ir}$. This condition may be imposed on depth estimates from Eq.~\ref{eq:selfcal_pair_fit} by clipping the estimates $1/Z(\x)$ that lie outside the range and their corresponding displacement estimates.

\paragraph{Non-uniform lens motion.}
Alternatively, a constraint on motion can be imposed by moving the lens at a non-uniform speed, i.e., $X_{ir}/t_{ir}$ differs between captures, where $X_{ir}$ is the lateral lens displacement along the baseline between capture $i$ and reference $r$. Assuming a constant scene velocity over the captures, i.e., the velocity $\dot{\bm d}(\x)=\bm d_i(\x)/t_{ir}$ is the same for every $i$, the gradient coefficient along the baseline becomes
\begin{equation}
    v_{1,i,x}(\x)=\frac{s_0}{pZ(\x)}\frac{X_{ir}}{t_{ir}}-\dot d_x(\x),
    \label{eq:supp_v1}
\end{equation}
which has two unknowns, $1/Z(\x)$ and $\dot d_x(\x)$, shared by all captures. With non-uniform lens motion, the coefficient of $1/Z(\x)$ changes between captures, while that of $\dot d_x(\x)$ does not. Thus, stacking Eq.~\ref{eq:selfcal_pair_fit} with the gradient coefficient of Eq.~\ref{eq:supp_v1} over two or more such captures and solving the least-squares problem determines both unknowns at every pixel, using both the differential defocus and the differential parallax cues. If $X_{ir}/t_{ir}$ is the same for all captures, the parallax and the displacement in $v_{1,i,x}$ are separated using the inverse depth given by the defocus term of Eq.~\ref{eq:selfcal_pair_fit}.

\paragraph{Per-pixel displacement without additional constraint.} When objects move independently and $\bm d_i(\x)$ is free at every pixel, the parallax term is absorbed into $\bm d_i(\x)$, and depth is determined by the differential defocus cue. In this case, which applies to the moving scenes of Table~\ref{tab:camera_motion}, parallax does not improve the depth or flow accuracy unless one of the constraints above is imposed.

\section{Prototype Hardware}
\label{supp:hardware}

\begin{figure}[ht]
    \centering
    \begin{tikzpicture}
        \node[anchor=south west, inner sep=0] (cad) at (0,0) {\includegraphics[width=0.7\linewidth]{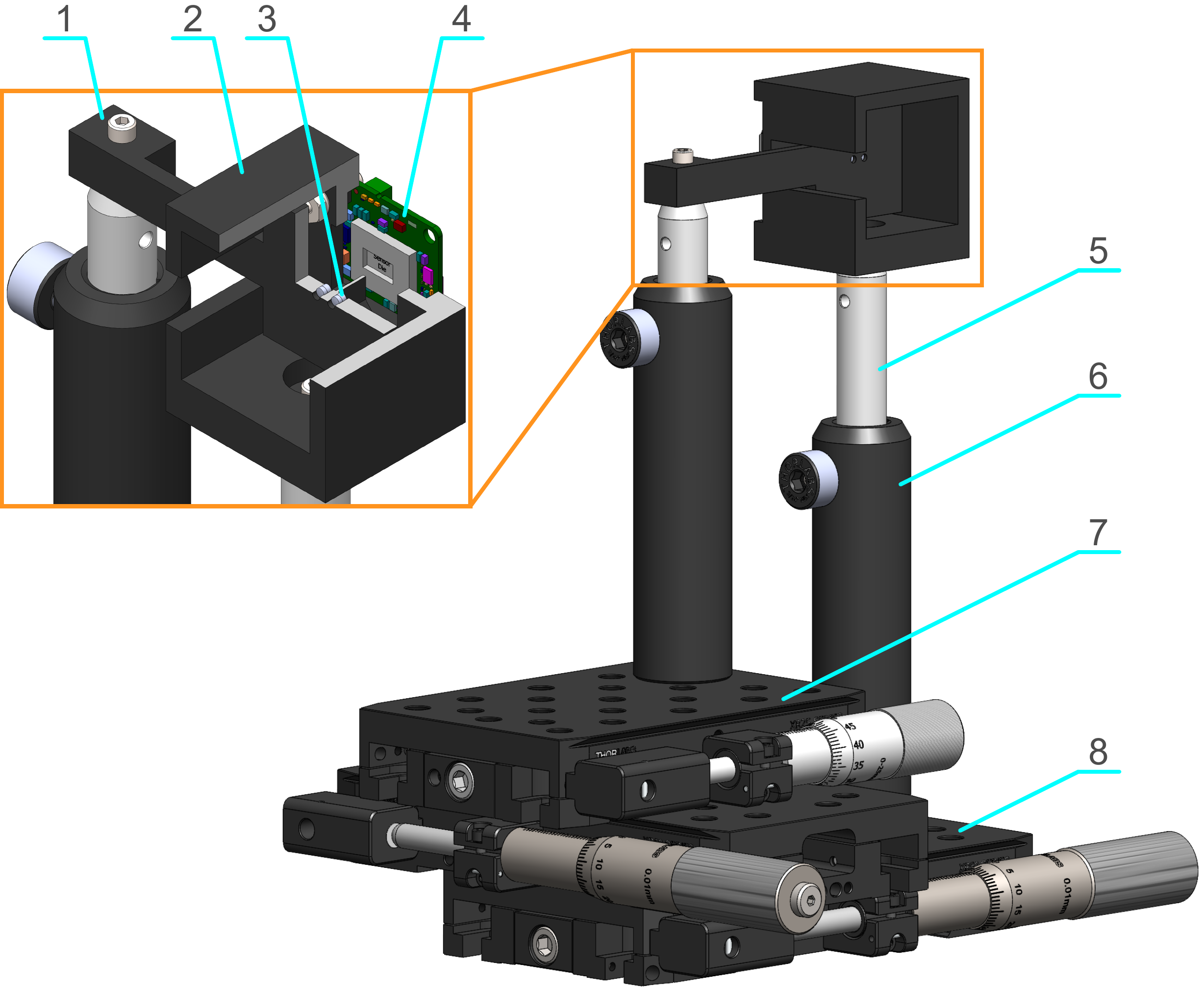}};
        \begin{scope}[x={(cad.south east)}, y={(cad.north west)}, every node/.style={font=\small\bfseries, text=red}, arr/.style={red, thick, -latex}]
            \node[anchor=west] (A) at (0.83, 0.32) {Lens lateral};
            \draw[arr] (A.west) -- (0.79, 0.27);
            \node (B) at (0.50, -0.05) {Lens axial};
            \draw[arr] (B.north) -- (0.57, 0.09);
            \node (C) at (0.86, -0.05) {Camera lateral};
            \draw[arr] (C.north) -- (0.88, 0.09);
        \end{scope}
    \end{tikzpicture}
    \begin{tabular}{@{}clcc@{}}
\toprule
No. & Part & Specification & Qty. \\
\midrule
1 & Lens mount & \makecell[c]{3D-printed, holds two lenses side by side\\(one used here)} & 1 \\
2 & Sensor housing & 3D-printed enclosure for the sensor & 1 \\
3 & Lens & Achromatic lens, $\varnothing$2\,mm, 12\,mm focal length & 1 \\
4 & Sensor &\makecell[c]{Basler dart daA3840-45um, board level without lens mount,\\$3840\times2160$ pixels of 2\,$\mu$m} & 1 \\
5 & Post & $\varnothing$1/2" stainless-steel optical post, 3" long & 2 \\
6 & Post holder & $\varnothing$1/2" spring-loaded post holder, 3" long & 2 \\
7 & Translation stage & Linear, 25\,mm travel & 1 \\
8 & Translation stage & Linear, 50\,mm travel & 2 \\
\bottomrule
\end{tabular}
    \caption{CAD rendering of the prototype (Fig.~\ref{fig:prototype}) and its parts list, both adapted from \cite{luo2026d3s}. The numbers in the rendering correspond to the rows of the table, and the micrometers are labeled in red with their functions.}
    \label{fig:CAD}
\end{figure}

The prototype follows the hardware design of \cite{luo2026d3s}. Fig.~\ref{fig:CAD} shows the prototype of Sec.~\ref{secsec:prototype} and lists its components, where the custom housing and lens mount are 3D printed; all other parts are off the shelf. The prototype is only one possible implementation of Focal Shift, since any mechanism that translates the lens laterally and axially between captures, or changes the optical power instead of the lens--sensor distance, provides the same two cues. The mount is capable of holding two lenses side by side for a binocular system. However, we only use one lens to implement Focal Shift.

\begin{figure}[ht]
    \centering
    \includegraphics[width=1.0\linewidth]{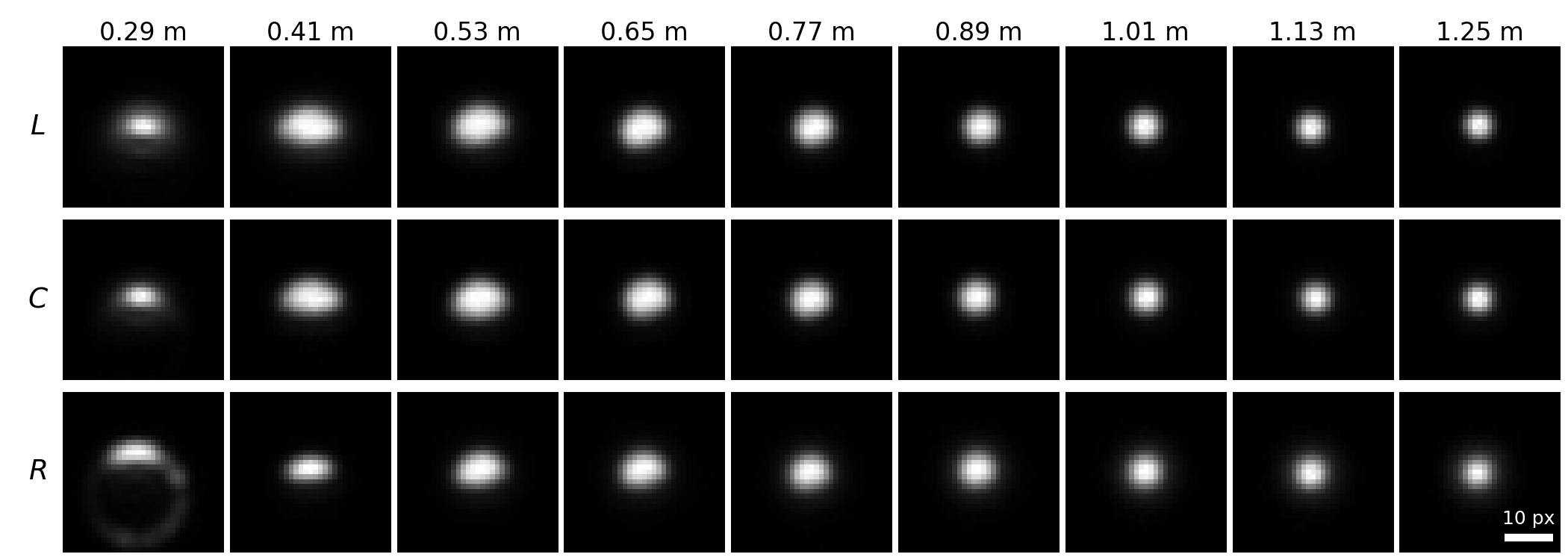}
    \caption{Measured PSFs of the prototype in the views $L$, $C$, and $R$ (rows) at every third measured depth from 0.29 to 1.25\,m (columns). Each panel is a $33\times33$\,px crop centered on the PSF and normalized to its own maximum. The scale bar is 10\,px.}
    \label{fig:psf}
\end{figure}

\paragraph{Point spread function.} Fig.~\ref{fig:psf} shows the PSFs of the three views, measured with a point source moved along the slide over the depth range of the front-parallel sweeps, from 0.29 to 1.25\,m in steps of 4\,cm. Over most of the range, the PSFs differ by only a few pixels between the views, which is favorable for the differential defocus cue. We note that at close distances, the captured PSFs become ring- and oval-shaped. This may be caused by occlusion of the light source during capture.

\section{Calibration Procedure}
\label{sec:calibration_procedure}

\begin{figure}[ht]
    \centering
    \includegraphics[width=1.0\linewidth]{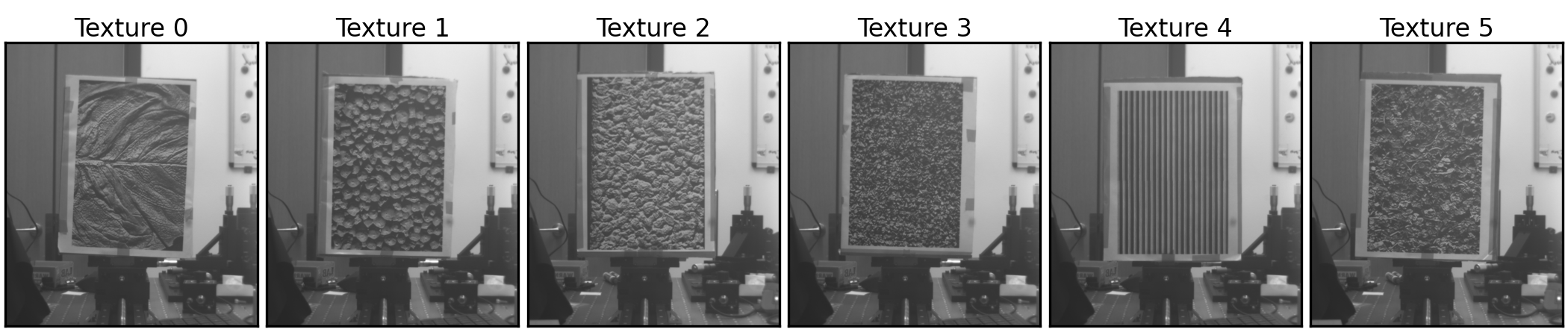}
    \caption{The six front-parallel textures mounted on the linear slide.}
    \label{fig:textures}
\end{figure}

This section details the calibration process summarized in Sec.~\ref{secsec:calibration}. We calibrate on six sweeps, one for each texture in Fig.~\ref{fig:textures}. In a sweep, the texture is mounted on a board that a linear slide places at 25 depths from 0.29 to 1.25\,m in steps of 4\,cm, and the three views $L$, $C$, and $R$ are captured at each depth. 

\subsection{Vanishing Points}
\label{secsec:vanishing}
When the board translates along the slide, the image of each view scales about a fixed vanishing point of the translation. For each view, we relate frames at consecutive slide positions by a similarity transform $(\bm M_n,\bm t_n)$, estimated from SIFT matching with RANSAC. The vanishing point is the common fixed point of these transforms,
\begin{equation}
    \bm x^\infty=\arg\min_{\bm x}\sum_{n}\left\lVert(\bm M_n-\mathrm{Id})\bm x+\bm t_n\right\rVert^2.
    \label{eq:vp_argmin}
\end{equation}

\subsection{Rectification}
\label{supp:rectification}
We rectify $L$ and $R$ to $C$ with similarity transforms, which align magnification, rotation, and vertical misalignment while preserving the depth-dependent parallax and defocus. The transforms are estimated on one reference sweep:
\begin{enumerate}
    \item \textbf{Feature matching:} For each frame of the sweep, we match ORB features between $C$ and each of the views $L$ and $R$, and estimate a similarity transform with RANSAC.
    \item \textbf{Shared transform:} We take the median scale, rotation, and vertical translation from Step 1 over all frames. The horizontal translation maps the vanishing point of the moving view onto that of $C$, which leaves the horizontal displacement between the views to Sec.~\ref{supp:offsets}.
    \item \textbf{Per-frame vertical refinement:} For calibration, any small vertical shift that remains in each frame of $L$ and $R$ from $C$ is measured with SIFT matching and removed. On captures without ground truth, the vertical offset is part of the displacement $\bm d_i$ estimated in Sec.~\ref{sec:acquisition}.
    \item \textbf{Warping:} Each moving view is resampled once with the complete transform using Lanczos interpolation to avoid additional blur on images, which can be induced by bilinear interpolation.
\end{enumerate}

\subsection{Lens Offsets}
\label{supp:offsets}
After rectification, let $d_j=x_C-x_j$ be the horizontal displacement of a scene point between $C$ and view $j\in\{L,R\}$, which follows
\begin{equation}
    d_j(Z)=\frac{\beta_j}{Z}+o_j,
    \label{eq:disparity_model}
\end{equation}
where $\beta_j/Z$ is the parallax and $o_j$ is a constant image offset. We measure the global horizontal displacement of each frame and fit Eq.~\ref{eq:disparity_model} against the known $1/Z$. While $\beta_j$ agrees across sweeps, the offsets $o_j$ change every time the lens is repositioned for each sweep. The latter is incorporated into the motion-induced displacement in Sec.~\ref{sec:acquisition}, but for calibration, we warp the frames to remove it from each sweep.

\subsection{Calibration Model}
\label{supp:cal_model}
Eq.~\ref{eq:real_coefficient_fit} is Eq.~\ref{eq:selfcal_depth} for the three views $L$, $C$, $R$ at $t=(-1,0,1)$, with $\lambda=(-\tfrac12,0,\tfrac12)$ and $w=(\tfrac16,\tfrac46,\tfrac16)$, so that $\dot I=(I_R-I_L)/2$ and $I=\sum_iw_iI_i$. Because each view has its own focal plane, its defocus term in $W$ is weighted by $1/Z_f^{(i)}$. Expanding $1/Z_f^{(i)}=\rho-1/(s_0+t_i\dot s)$ to first order in $\dot s$ gives $1/Z_f^{(i)}\approx1/Z_f+t_i\dot s/s_0^2$, where $Z_f=(\rho-1/s_0)^{-1}$. Therefore
\begin{equation}
\begin{aligned}
    \sum_iw_i\frac{I_i}{Z_f^{(i)}}&\approx\sum_{i}w_i I_i \left(\frac{1}{Z_f}+\frac{t_i\dot s}{s_0^2}\right)\\
    &=\frac{I}{Z_f}+\frac{\dot s}{s_0^2}\sum_{i}w_i t_i I_i.
\end{aligned}
    \label{eq:supp_q_definition}
\end{equation}
We let $Q=\sum_{i}w_i t_i I_i=\frac{1}{6}(I_R-I_L)$.
Substituting Eq.~\ref{eq:supp_q_definition} into Eq.~\ref{eq:selfcal_depth} and collecting the terms gives
\begin{equation}
    \dot I\approx\underbrace{\frac{s_0}{p}|\dot\X_c|}_{c_1}\,u\,I_x\underbrace{-\,\alpha}_{c_2}\,u\,\nabla^2I+\underbrace{\frac{\alpha}{Z_f}}_{c_3}\nabla^2I+\underbrace{\frac{\alpha\dot s}{s_0^2}}_{c_4}\nabla^2Q .
\end{equation}
Using the front-parallel texture sweeps, i.e., known image derivatives and ground truth depths, we fit the four coefficients $c_{1:4}$ freely, i.e., without imposing the relations among them given by the optical model, by solving a least-squares problem. 

The coefficients fitted from all six textures are $c_1=1.706$\,px\,m, $c_2=-1.293$\,px$^2$\,m, $c_3=2.452$\,px$^2$, and $c_4=0.933$\,px$^2$. Since $c_2=-\alpha$ with $\alpha=(A/p)^2\dot s$, we derive the effective aperture from the fitted $c_2$,
\begin{equation}
    A=p\sqrt{-c_2/\dot s}=0.227\,\text{mm},
\end{equation}
with $p=2\,\mu$m and $\dot s=0.1$\,mm. In simulation, we used $A=0.25$\,mm as our effective aperture size.

\subsection{Depth and Flow Estimation}
\label{supp:cal_apply}
To estimate the depth and flow in a scene, we use the rectification parameters estimated on the reference sweep, i.e., the vanishing points (Sec.~\ref{secsec:vanishing}) and the similarity transforms (Sec.~\ref{supp:rectification}), and warp $L$ and $R$ to $C$. Unlike in calibration (Sec.~\ref{supp:rectification} and Sec.~\ref{supp:offsets}), the lens offsets and any remaining vertical shifts are not removed separately, as they are part of the motion-induced displacement $\bm d_i$, which we estimate and compensate with the procedure of Sec.~\ref{sec:acquisition} using the coefficients $c_{1:4}$ fitted as detailed in Sec.~\ref{supp:cal_model}.

\section{Synthetic Data and Simulation}
\label{supp:synthetic}

\subsection{Image Formation}
\label{supp:image_formation}

We rendered datasets with the optics of Sec.~\ref{sec:simulation}: $s_0=12.2$\,mm, $A=0.25$\,mm, $p=2\,\mu$m, and $\rho_0=83.33$\,D. Each surface point at depth $Z$ seen with optical power $\rho$ is blurred by a Gaussian PSF with standard deviation
\begin{equation}
  \sigma(Z,\rho)=\frac{As_0}{p}\left(\frac{1}{Z-Z_c}+\frac{1}{s_0}-\rho\right)\ \text{px}.
  \label{eq:supp_psf_sigma}
\end{equation}
A defocus change $\Delta \sigma$ can be simulated with either $\dot \rho$ or $\dot{s}$, and for the same defocus change, $\dot \rho=\frac{1}{s_0^2}\dot s$. For $\dot s=0.1$\,mm, we use the equivalent change in optical power $\dot \rho=0.672$\,D. Note that the magnification change between captures is not simulated, because it is removed by the rectification transform in Sec.~\ref{supp:rectification} in real-world captures.

We render the scenes in the LS dataset with the layered image formation of~\cite{xu2025blurry,guo2019compact}. For each capture, we reproject every layer, i.e., the background and each object, to the lens position of that capture at twice the output resolution and then downsample it. To blur a layer whose depth varies, we blur 96 copies of it at equally spaced depths across its depth range with Eq.~\ref{eq:supp_psf_sigma}, and interpolate linearly between the two copies nearest to the depth of each pixel. The alpha mask of each object goes through the same blur, and we composite the objects over the background from far to near. Finally, we add Poisson noise at 2000 photons per unit intensity and Gaussian read noise with a standard deviation of 3 photons. For FP, we follow a similar process but with only one layer in each scene.

\subsection{Configuration for Each Method}
\label{supp:capture_groups}

For the simulation in Table~\ref{tab:sim}, each method has its own configuration of captures. Therefore, we render each scene in four configurations, as summarized in Table~\ref{tab:supp_groups}.

For Focal Flow, we simulated the defocus using an axial motion $\dot Z=0.5$\,mm per capture. For Defocus + Parallax, Focal Shift and Differential Parallax use all three captures, whereas DFSI, BM, and SGBM use only the end captures. For FD, we use the aperture pattern of Zhou et al.~\cite{zhou2009coded}. The ``same focus'' variants of BM and SGBM pair the Defocus capture at $\rho_0+\Delta\rho/2$ (lens position 0) with the Defocus + Parallax capture at $\rho_0+\Delta\rho/2$ (lens position $B$), i.e., a 0.6\,mm baseline without a focus difference.

\begin{table}[h]
\centering
\small
\caption{Capture configurations rendered for every synthetic scene. $B=0.6$\,mm is the lateral span of Focal Shift and $\Delta\rho=1.344$\,D.}
\label{tab:supp_groups}
\begin{tabularx}{\linewidth}{@{}p{0.16\linewidth}p{0.11\linewidth}p{0.31\linewidth}X@{}}
\toprule
Configuration & Lens position & Optical power & Used by \\
\midrule
Defocus + Parallax & $0$, $B/2$, $B$ & $\rho_0-\Delta\rho/2$, $\rho_0$, $\rho_0+\Delta\rho/2$ & Focal Shift, Differential Parallax, DFSI\cite{li2010dual}, BM\cite{konolige1998small_BM}, SGBM\cite{hirschmuller2008stereo_SGBM} \\
Defocus & $0$ & $\rho_0-\Delta\rho/2$, $\rho_0+\Delta\rho/2$ (and $\rho_0$) & Focal Split\cite{luo2025focal}, DfDW-LDFD\cite{tang2017depth} \\
Axial motion & $0$ & $\rho_0$ & Focal Flow\cite{alexander2018focal} \\
Coded aperture & $0$, $B$ & $\rho_0-\Delta\rho/2$, $\rho_0+\Delta\rho/2$ & FD\cite{takeda2013fusing} \\
\bottomrule
\end{tabularx}
\end{table}

\subsection{Moving LS Scenes}
\label{supp:moving_scenes}

For Table~\ref{tab:camera_motion} and Fig.~\ref{fig:sim_motion}, the 30 LS scenes are rendered with every layer moving independently, with each layer receiving its random lateral and axial directions, at 0.25, 0.5, and 1\,px per capture laterally at the median depth and 0.5, 1, and 2\,mm per capture axially. For Focal Shift, lens offsets are added such that the end captures are shifted by $+\bm o$ and $-\bm o$ with $\bm o$ drawn uniformly from $[-1,1]^2$\,px per scene, and the center capture is shifted by a second offset drawn uniformly from $[-0.5,0.5]^2$\,px. Focal Flow and DfDW-LDFD receive the same object motion without lens offsets. For the static-offset row of Table~\ref{tab:camera_motion}, we use the static LS scenes with lens offsets and implement Sec.~\ref{sec:acquisition} assuming a constant global scene offset.

\subsection{Baseline Implementation}
We run the baseline methods on the configurations of Table~\ref{tab:supp_groups}. Methods that compute image derivatives use the same Gaussian derivative filters (standard deviation 3\,px) and $31\times31$ windows as Focal Shift unless stated otherwise. Search-based methods search depths (or corresponding disparities) within 0.3 to 2.5\,m on LS and 0.08 to 2.7\,m on FP. Baseline parameters follow the original papers where given, and are otherwise set as listed in Table~\ref{tab:supp_baselines}.

\begin{table}[h]
\centering
\small
\caption{Baseline settings in Tables~\ref{tab:sim} and~\ref{tab:camera_motion}. Configurations refer to Table~\ref{tab:supp_groups}.}
\label{tab:supp_baselines}
\begin{tabular}{@{}lp{0.68\linewidth}@{}}
\toprule
Method & Settings \\
\midrule
Differential Parallax & Defocus + Parallax, all three captures; Eq.~\ref{eq:d3ls} without the defocus terms; $R^2$ confidence (Eq.~\ref{eq:confidence}). We used the same differently defocused input as Focal Shift. \\
Focal Split (Original)~\cite{luo2025focal} & Defocus, the two captures at $\rho_0\pm\Delta\rho/2$; original confidence. \\
Focal Split (Refined) & Defocus, all three captures; $R^2$ confidence (Eq.~\ref{eq:confidence}). \\
Focal Flow~\cite{alexander2018focal} & Axial motion, the three captures at $-0.5$, $0$, and $+0.5$\,mm; $71\times71$ windows. \\
DfDW-LDFD~\cite{tang2017depth} & Defocus, the two captures at $\rho_0\pm\Delta\rho/2$; 32 depth samples. Static scenes (Table~\ref{tab:sim}): $31\times31$ patches, noise standard deviation 0.0156. Moving scenes (Table~\ref{tab:camera_motion}): $9\times9$ patches, noise standard deviation 0.01, flow search radius 3\,px, where the patch size and flow search radius are chosen as recommended by the paper. Results with $31\times31$ patches are given in Sec.~\ref{supp:sim_additional}. \\
FD~\cite{takeda2013fusing} & Coded aperture, both captures; 64 depth samples; Wiener constant $10^{-3}$; window 63\,px (LS) and 39\,px (FP). \\
DFSI~\cite{li2010dual} & Defocus + Parallax, the two end captures; 64 depth samples; smoothness weight 32; three $\alpha$-expansion cycles. \\
BM~\cite{konolige1998small_BM} & Defocus + Parallax, the two end captures; OpenCV StereoBM with block size 31, uniqueness ratio 10, texture threshold 10. \\
SGBM~\cite{hirschmuller2008stereo_SGBM} & Defocus + Parallax, the two end captures; OpenCV StereoSGBM with block size 5, uniqueness ratio 10, maximum left-right disparity difference 1. \\
BM / SGBM (same focus) & Defocus capture at $\rho_0+\Delta\rho/2$ paired with the Defocus + Parallax capture at $\rho_0+\Delta\rho/2$ (Sec.~\ref{supp:capture_groups}); settings as above. \\
\bottomrule
\end{tabular}
\end{table}

\subsection{Evaluation Protocol}
\label{supp:evaluation}
We exclude pixels within 32\,px (LS) or 45\,px (FP) of the image border, and discard predicted depths above the 99.9th percentile of each image before any confidence filtering to prevent extreme values from influencing results. In Table~\ref{tab:sim}, methods with a confidence metric keep their 70\% most confident pixels per image; in Table~\ref{tab:camera_motion}, Focal Shift keeps $C\ge0.5$ with the depth assembly of Sec.~\ref{sec:acquisition}. Methods with only a validity mask keep all accepted pixels within the 99.9th percentile. The RoA is the longest contiguous depth interval in which the mean relative depth error stays below 10\%. To find this interval, we compute the mean relative error as a function of the true depth. On FP, every scene is a plane at one of 13 depths, so we average the error over each plane. On LS, the true depths vary continuously, so the mean error at a depth $Z$ is a Gaussian-weighted average over all pixels, with a standard deviation of 0.15\,m in true depth. In Table~\ref{tab:camera_motion}, the depth RoA pools the three velocity levels, and the flow RoA requires an EPE below 0.5\,px at every velocity level.

\subsection{Additional Information on Simulation}
\label{supp:sim_additional}
\begin{figure}[h]
\centering
\includegraphics[width=0.48\linewidth]{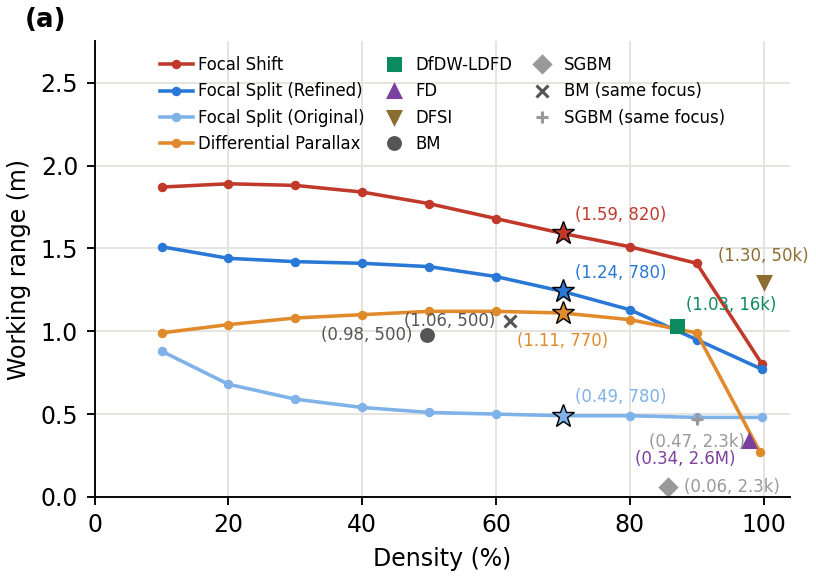}\hfill
\includegraphics[width=0.48\linewidth]{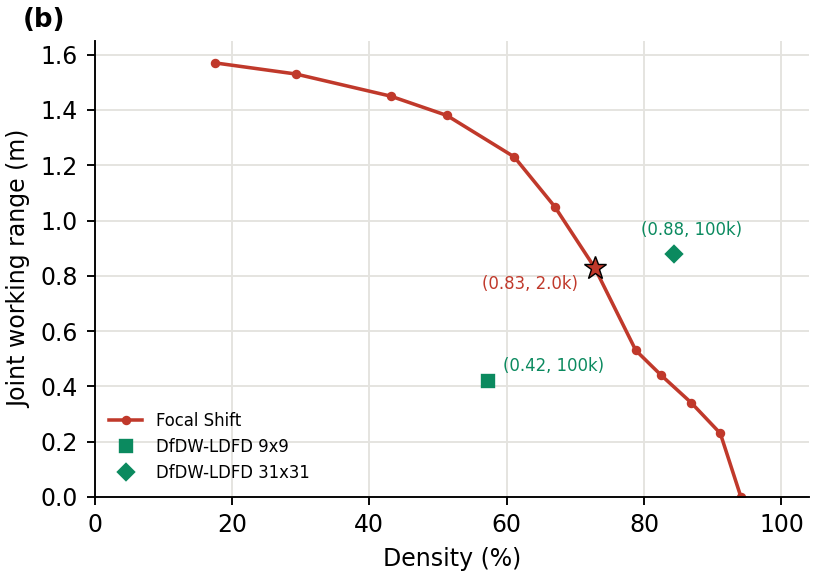}
\caption{Working range versus density. (a) Static LS scenes (Table~\ref{tab:sim}). (b) Moving LS scenes (Table~\ref{tab:camera_motion}). Labels give (working range or joint working range in m, FLOPs/px). DfDW-LDFD requires more computation when optical flow estimation is enabled.}
\label{fig:supp_density}
\end{figure}

\paragraph{Density in Table~\ref{tab:sim}.}
We note that methods in Table~\ref{tab:sim} have varying densities. While methods with a confidence metric keep a fixed 70\% of pixels, some methods do not have a confidence metric and setting a fixed density for them is not practical. Therefore, we show in Fig.~\ref{fig:supp_density}a the working range of each method in Table~\ref{tab:sim} (LS) as a function of density. Methods with a confidence metric are curves obtained by varying the kept fraction from 10\% to 100\%, with the reported values at 70\% marked by stars; methods with only a validity mask are single points at their own density. Focal Shift has the longest working range among the methods with a confidence metric at every density. Among the methods with only a validity mask, DFSI retains all pixels and reaches a working range of 1.30\,m, longer than Focal Shift at 100\% density (0.80\,m), but at about 60 times the computational cost (50k vs.\ 820 FLOPs/px).

\paragraph{Patch size of DfDW-LDFD.}
In Sec.~\ref{sec:camera_motion}, we evaluated DfDW-LDFD \cite{tang2017depth} and Focal Flow \cite{alexander2018focal} against Focal Shift. While we have chosen the patch sizes to match the values provided by the original papers, i.e., $9\times 9$ for \cite{tang2017depth} and $71\times 71$ for \cite{alexander2018focal}, we further determined that the small $9\times 9$ patch size contributed to the low accuracy of DfDW-LDFD in Table~\ref{tab:camera_motion}. Thus, we supplement the evaluation with a $31\times31$ patch for DfDW-LDFD, the same window as Focal Shift. Fig.~\ref{fig:supp_density}b shows the joint working range in Table~\ref{tab:camera_motion} as a function of density, pooled over the three velocity levels, and the curve of Focal Shift is obtained by varying the confidence threshold and applying a $5\times 5$ depth assembly. With the same patch size, DfDW-LDFD reaches a joint working range of 0.88\,m at 84\% density, compared with 0.34\,m for Focal Shift at the same density, at about 50$\times$ the computational cost ($\sim$100k vs.\ 2.0k FLOPs/px). The confidence metric of Focal Shift instead allows a trade-off between accuracy and density, such that below about 70\% density, Focal Shift has a longer joint working range than DfDW-LDFD with $31\times31$ patches, e.g., about 1.2\,m at 60\% density. Thus, with matched patch sizes, DfDW-LDFD reaches a longer joint working range at high density, while Focal Shift reaches a longer one at lower density with about 2\% of the computational cost.

\section{Computational Cost}
\label{supp:flops}

We detail the per-pixel operation counts reported in Tables~\ref{tab:sim} and~\ref{tab:camera_motion}. Directly evaluating a separable filter as two 31-tap 1D convolutions costs $2\times31$ multiply-adds, or 124 FLOPs/px. We compute box-window sums with running updates whose arithmetic cost is independent of the window size. For search-based methods~\cite{li2010dual,tang2017depth,takeda2013fusing,konolige1998small_BM,hirschmuller2008stereo_SGBM}, we estimate the cost by multiplying the per-candidate cost by the number of candidates.

\paragraph{Focal Shift.}
Table~\ref{tab:supp_flops} lists the steps of Focal Shift on static scenes with $N=3$. By linearity, we filter the temporal difference once, and the Simpson combinations $\sum_iw_iI_i$ and $\sum_iw_iI_i/Z_f^{(i)}$ are formed before filtering, so only six separable filters are needed.

\begin{table}[h]
\centering
\small
\caption{Approximate FLOPs per pixel of static Focal Shift with three captures.}
\label{tab:supp_flops}
\begin{tabular}{@{}lr@{}}
\toprule
Step & FLOPs/px \\
\midrule
Smoothed temporal difference $\dot I$ (one filter) & 124 \\
$I_x$ of $\sum_iw_iI_i$ (one filter) & 124 \\
$\nabla^2$ of $\sum_iw_iI_i$ (two filters) & 248 \\
$\nabla^2$ of $\sum_iw_iI_i/Z_f^{(i)}$ (two filters) & 248 \\
Image combinations, $V$, $W$, $VW$, $V^2$, $W^2$, window sums, $\hat Z$, $R^2$, $C$ & $\approx$ 75 \\
\midrule
Total & $\approx$ 820 \\
\bottomrule
\end{tabular}
\end{table}

With motion-induced displacements (Table~\ref{tab:camera_motion}), the two pair fits of Eq.~\ref{eq:selfcal_pair_fit} add the first and second derivatives of the two pair means (eight separable filters, $\approx$1.0k FLOPs/px) and a least-squares system with five unknowns per window ($\approx$0.2k FLOPs/px). With the compensation of Eq.~\ref{eq:selfcal_displacement_compensation} and the depth estimate above, the total is about 2.0k FLOPs/px.

\paragraph{Baseline methods.}
Differential Parallax and Focal Split run the same feature pipeline with either the defocus or the parallax coefficients set to zero, respectively, and differ from Focal Shift only in the per-pixel arithmetic (770 and 780 FLOPs/px).
Focal Flow is also closed-form, and its derivative filters and the window sums give about 1.1k FLOPs/px. DfDW-LDFD evaluates each of its 32 depth candidates with a defocus equalization and a patch cost, about 16k FLOPs/px in total. With flow estimation, DfDW-LDFD performs a search over flow, raising its cost to about 100k FLOPs/px. FD deconvolves each of its 64 depth candidates with a Wiener filter over large windows, about 2.6M FLOPs/px. DFSI evaluates 64 depth candidates and refines them by graph cuts, about 50k FLOPs/px, though its actual run time takes much longer since the graph-cut iterations are sequential and memory-bound.

The OpenCV implementations of BM and SGBM~\cite{opencv_library_implementation} aggregate matching costs over box windows using running sums. After initialization, each update adds the entering contribution and subtracts the leaving one. This keeps the arithmetic per update independent of the window size, while the dependency on the previous sum limits direct parallelism along the scan.

We include the estimates for BM and SGBM (about 500 and 2.3k fixed-point operations per pixel, respectively) in the \emph{Estimated FLOPs/px} column of Table~\ref{tab:sim} to give a rough sense of arithmetic workload across methods. The same DfDD arithmetic steps can be carried out in fixed point with the same nominal operation count. For example, SpiderCam~\cite{Ferreira2026SpiderCam} uses fixed-point preprocessing and half-precision floating point for depth estimation. Execution cost depends on the operation type, numerical precision, and hardware.

\section{Additional Real-World Depth and Flow Maps}
\label{supp:real_maps}

\begin{figure*}[p]
  \centering
  \includegraphics[width=\linewidth,height=0.92\textheight,keepaspectratio]{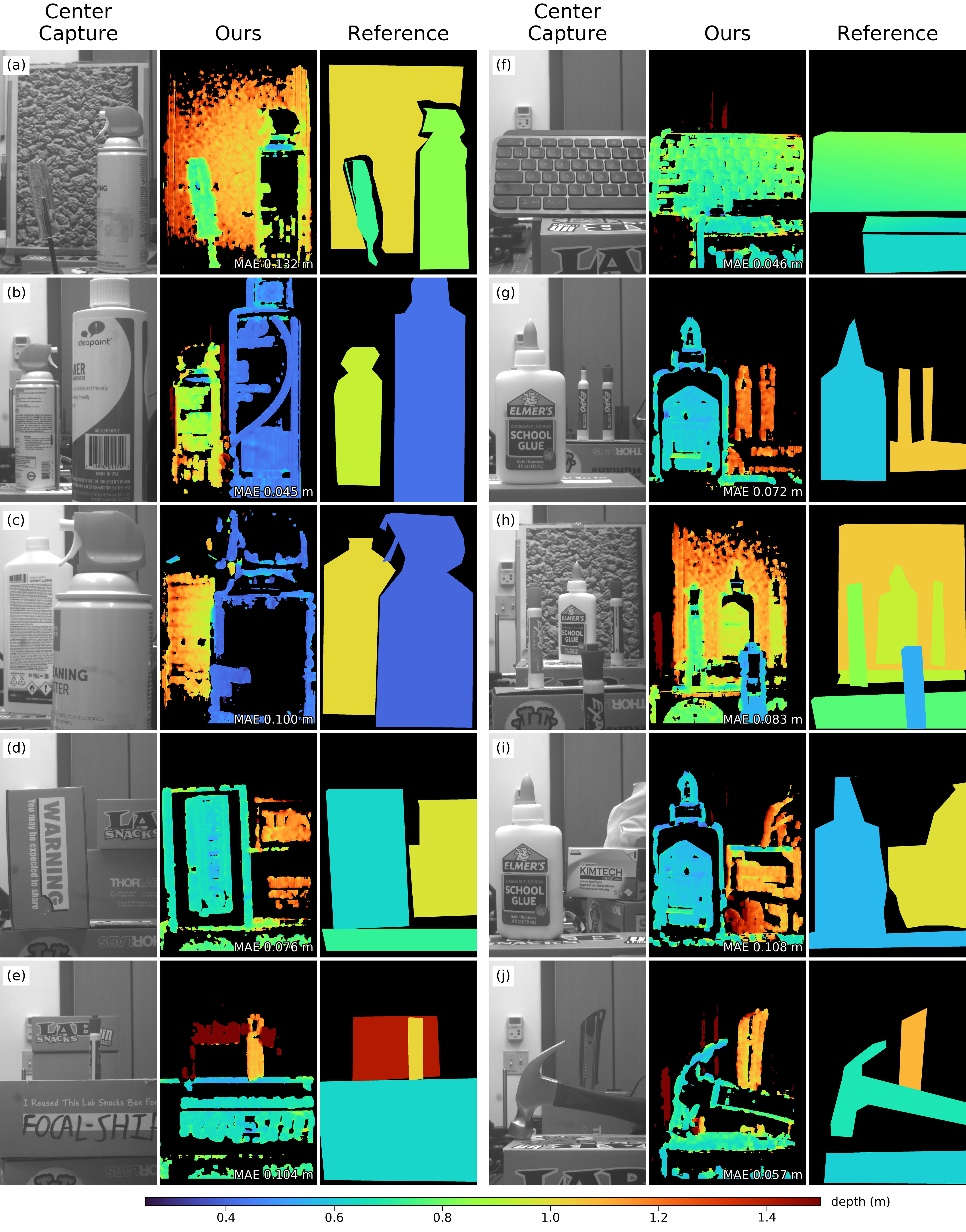}
  \caption{Additional static scenes captured by the prototype, processed as Fig.~\ref{fig:real-world}.}
  \label{fig:supp_real_static}
\end{figure*}

\begin{figure*}[p]
  \centering
  \includegraphics[width=\linewidth,height=0.92\textheight,keepaspectratio]{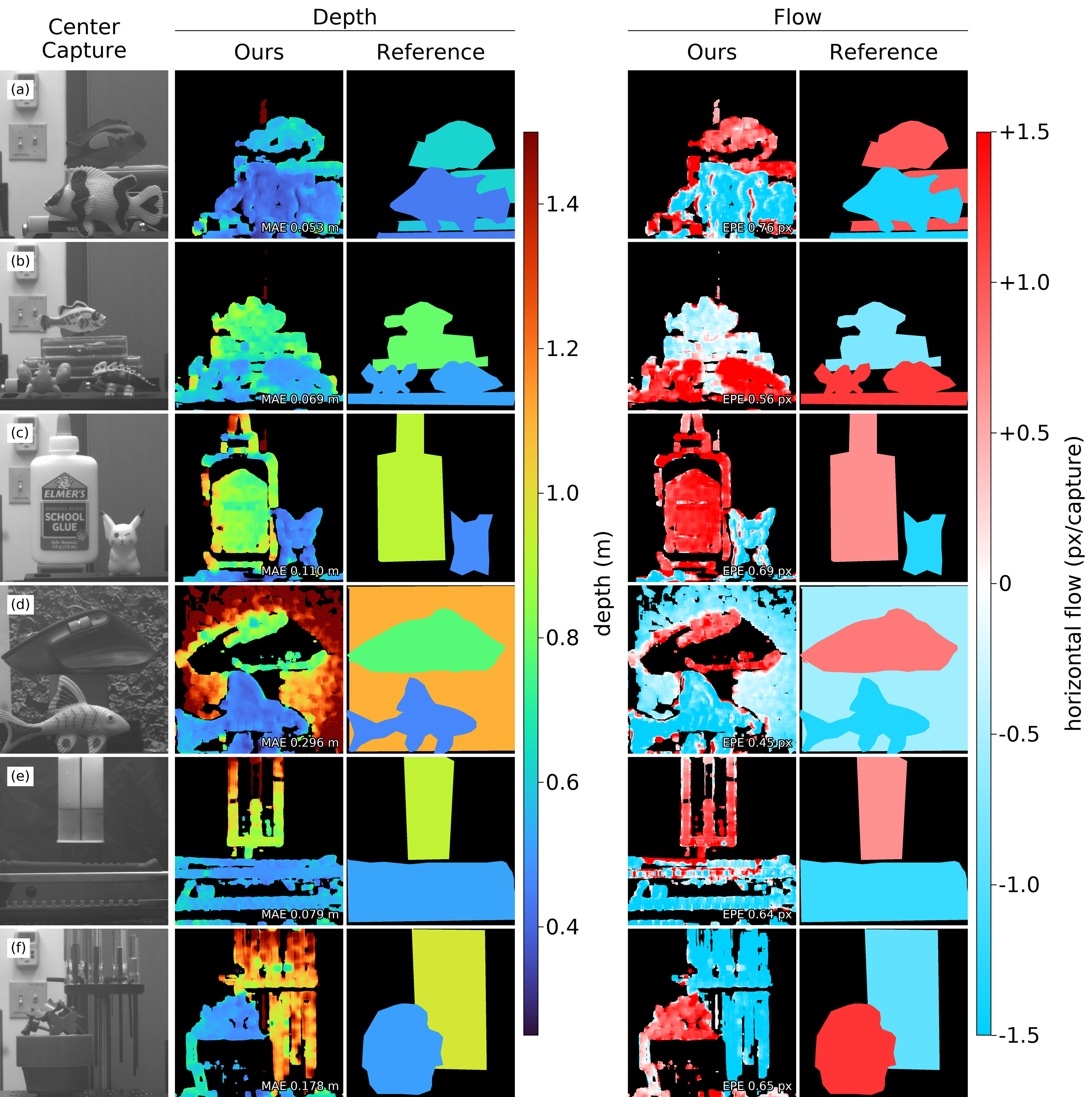}
  \caption{Additional scenes with objects moving laterally between captures, processed as Fig.~\ref{fig:real-motion}.}
  \label{fig:supp_real_motion}
\end{figure*}

In this section, we present additional depth maps and optical flow maps in Fig.~\ref{fig:supp_real_static} and Fig.~\ref{fig:supp_real_motion}. The MAE and EPE in each panel are computed over the pixels that have both an assembled estimate ($C\ge0.5$, Eq.~\ref{eq:depth_map_visualization}) and a reference value. We note that reference maps are obtained from tape measurements or known object sizes and may not accurately reflect the true depths, e.g., for curved objects such as bottles, whose depth varies over their surfaces. In several scenes, e.g., Fig.~\ref{fig:supp_real_static}d and g, the depth of farther objects is overestimated compared to the reference maps. This likely comes from the error in the global displacement between views, which is estimated with a single median value for static scenes (Sec.~\ref{sec:acquisition}). In Fig.~\ref{fig:supp_real_motion}, the estimated flow follows the direction of the reference object motion in all scenes. As observed in Fig.~\ref{fig:real-motion}, depth estimates are less accurate away from the vanishing point, where the displayed window extends beyond the $861\times861$ calibration region and the ideal coefficients vary across the field of view due to non-ideal optics.

\end{document}